\documentclass{article}
\pdftrailerid{}
\usepackage{microtype,graphicx,booktabs,float,amsmath,amssymb,amsthm}
\usepackage{upquote}
\usepackage[hyperfootnotes=false]{hyperref}
\usepackage[preprint]{sdtwpreprint}
\hypersetup{pdfsubject={Preprint},pdfdisplaydoctitle=true}
\newcommand{\FirstAuthor}{Yechan Cho}
\newcommand{\SecondAuthor}{Jaeson Jang}
\newcommand{\FirstInstitute}{Center for Brain Convergence Research, Brain Science Institute, Korea Institute of Science and Technology, Seoul,~Republic~of~Korea}
\newcommand{\SecondInstitute}{Division of Bio-Medical Science \& Technology, University~of~Science~and~Technology, Daejeon,~Republic~of~Korea}

\hypersetup{pdfauthor={\FirstAuthor, \SecondAuthor}}
\newcommand{\PreprintByline}{%
  \begin{icmlauthorlist}
  \textbf{\FirstAuthor}\qquad
  \textbf{\SecondAuthor}\\[4pt]
  {\fontsize{8}{10}\selectfont \FirstInstitute\\[1pt]\SecondInstitute\par}
  \end{icmlauthorlist}%
}

\makeatletter
\renewcommand{\printAffiliationsAndNotice}[1]{\global\icml@noticeprintedtrue}
\makeatother

\newcommand{\ThresholdRows}{
iid & 453 & 451 & 417 & 14.14 & 1.340 & 4.22 \\
walk & 715 & 658 & 488 & 4.45 & 0.129 & 1.48 \\
smooth & 584 & 486 & 388 & 5.92 & 0.016 & 2.23 \\
UCR & 736 & 631 & 521 & 5.89 & 0.027 & 1.87 \\
\midrule All & 2,488 & 2,226 & 1,814 & 6.92 & 0.088 & 2.19 \\
}
\newcommand{\DetectTotal}{2,488}
\newcommand{\DetectHigh}{1,814}
\newcommand{\UnresolvedMid}{4}
\newcommand{\UnresolvedHigh}{27}
\newcommand{\RelDepthLow}{0.15}
\newcommand{\RelDepthHigh}{0.42}
\newcommand{\EffTempRows}{
$\le 10^{-0.5}$ & 1/384 & 1/126 & 2/42 & 33/136 \\
$(10^{-0.5},10^{0.5}]$ & 104/267 & 120/252 & 64/136 & 121/229 \\
$(10^{0.5},10^{1.5}]$ & 298/319 & 252/283 & 229/261 & 225/267 \\
$(10^{1.5},10^{2.5}]$ & 50/54 & 244/260 & 258/276 & 242/259 \\
$(10^{2.5},10^{3.5}]$ & -- & 94/99 & 31/215 & 103/107 \\
$>10^{3.5}$ & -- & 4/4 & 0/94 & 12/26 \\
}
\newcommand{\EffLowSynthetic}{4/552}
\newcommand{\EffLowUcr}{33/136}
\newcommand{\SmoothHotUndetected}{278}
\newcommand{\SmoothHotShallow}{98}
\newcommand{\SmoothHotNone}{17}
\newcommand{\TwoPiMin}{4\times10^{-58}}

\newcommand{\UcrRows}{%
BFGS & Ordinary $D$ & 0.0334 & 32 & 25 & 9 & 1 & 0 & 4 & 18 & 20 \\
 & Sharp $S$ & 0.488 & 32 & 32 & 24 & 21 & 6 & 20 & 25 & 29 \\
 & Matched log $D$ & 0.000561 & 0 & 0 & 0 & 0 & 0 & 0 & 0 & 0 \\
\midrule
L-BFGS-B & Ordinary $D$ & 0.0334 & 32 & 26 & 9 & 1 & 0 & 4 & 18 & 19 \\
 & Sharp $S$ & 0.483 & 32 & 32 & 24 & 21 & 5 & 18 & 24 & 29 \\
 & Matched log $D$ & 0.000531 & 0 & 0 & 0 & 0 & 0 & 0 & 0 & 0 \\
}

\newtheorem{theorem}{Theorem}
\newtheorem{corollary}{Corollary}
\newtheorem{proposition}[theorem]{Proposition}
\newcommand{\RR}{\mathbb R}
\newcommand{\E}{\mathbb E}
\newcommand{\Cov}{\operatorname{Cov}}
\newcommand{\ctr}{\mathcal C}
\newcommand{\padgap}{L_{\mathrm{pad}}}
\newcommand{\zsc}{\mathrm z}
\icmltitlerunning{Better Than a Perfect Match? When Soft-DTW Divergences Reward Distortion}
\begin{document}
\twocolumn[
\icmltitle{Better Than a Perfect Match?\texorpdfstring{\\}{ }When Soft-DTW Divergences Reward Distortion}
\PreprintByline
\icmlkeywords{soft-DTW, time series, loss functions, alignment kernels, counterexamples}
\vskip 0.16in
]
\printAffiliationsAndNotice{}
\begingroup
\setlength{\leftmargini}{0pt}
\begin{abstract}
Soft-DTW divergences were introduced to tolerate temporal misalignment while ensuring that exact matches receive the lowest loss. Here, we show that both the ordinary and sharp divergences can instead reward distorted predictions under the standard squared Euclidean cost. Using simple, strictly increasing signals with only ten time points each, we demonstrate two distinct failures: an exact match can be a strict local minimum yet be outperformed by a different signal, or it can be a saddle point where arbitrarily small distortions reduce both losses. We further generalize these constructions to longer sequences. Among finite, symmetric, nonnegative ground costs vanishing at equality, we show that no nonzero temperature-independent smooth cost on the real line guarantees ordinary divergence nonnegativity across all temperatures, whereas a temperature-matched logarithmic correction restores this guarantee. For the sharp divergence, even at a fixed temperature, every nonzero length-independent cost in this class fails on sufficiently long signals. In model classes admitting certain shared linear readout updates from an exact fit, minimizing expected alignment loss prevents vanishing reconstruction error even with noiseless labels. Exploratory neural network experiments show that reconstruction accuracy can deteriorate as training loss continues to decrease.
\end{abstract}
\endgroup

\section{Introduction}
Suppose a model reproduces a recorded signal exactly. A second model predicts a peak a little late. An alignment loss should give partial credit to the second prediction while ranking the first highest. Could the first model improve its score by distorting its output? Here, we show that an imperfect prediction can receive a lower loss than an exact match under both the ordinary and sharp soft-DTW divergences.

Soft dynamic time warping (soft-DTW) allows multiple alignments even for identical signals \citep{cuturi2017}. \citet{blondel2021} subtract self-alignment terms so that the ordinary and sharp divergences vanish at agreement. Their Table~1 marks both as nonnegative and minimized at equality. As its caption notes, their Proposition~4 proves only stationarity for squared cost. The authors conjecture nonnegativity for both. However, a zero gradient at an exact match does not necessarily imply that the match minimizes the loss, either locally or globally.

In seismic interpolation, \citet[Sec.~2.2]{xu2026} describe self-centering as resolving the problem of negative scores. \citet[pp.~6, 14]{holder2026} treat ordinary nonnegativity under squared cost as established. We identify the gap in their kernel argument.

\begin{figure*}[t]
\centering\includegraphics[width=\textwidth]{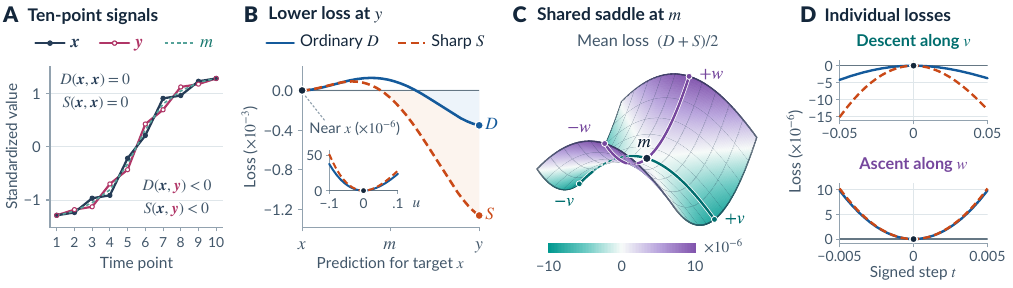}
\caption{Both ordinary and sharp soft-DTW divergences can favor an imperfect prediction over an exact match, even with just ten time points.
\textbf{A} Standardized signals $x$, $y$ and their standardized midpoint $m=\zsc(x+y)$. Both losses are zero for a perfect prediction ($x$) but negative for an imperfect one ($y$).
\textbf{B} Along $\zsc(x+u(y-x))$, both losses initially rise (inset) before falling below zero. An exact match is a strict local minimum but not a global minimum.
\textbf{C} At the same temperature $\gamma_0$, an exact match at $m$ is no longer even a local minimum. Height and color show $(D+S)/2$ at $\zsc(m+av+bw)$.
\textbf{D} Both losses fall along $v$ (top) and rise along $w$ (bottom), revealing a shared saddle at $m$. The step ranges differ tenfold.}\label{fig:loss}
\end{figure*}

Theorem~\ref{thm:saddle} refutes both nonnegativity conjectures. How close can a prediction with lower loss be to the target? For the pair in Figure~\ref{fig:loss}A, agreement at either endpoint is a strict local minimum, yet the other endpoint scores better. At the standardized midpoint, arbitrarily small changes lower both losses while preserving mean, variance and order.

\paragraph{Can changing the cost fix this?}
For smooth even residual costs with a positive quadratic term, both failures persist as temperature scales with squared amplitude near zero (Theorem~\ref{thm:fixed-cost}). No nonzero fixed smooth cost on the line guarantees ordinary nonnegativity across temperatures (Proposition~\ref{prop:fixed-impossible}). The log correction of \citet{blondel2021} fails at fixed scale. Matching its scale to temperature restores ordinary nonnegativity. Even at fixed temperature, every length-independent cost distinguishing two symbols admits negative sharp scores on long signals (Theorem~\ref{thm:sharp-impossible}).

\paragraph{From one output to a predictor.}
A change that helps one example could hurt another. For targets near the midpoint, a single change to a free linear readout improves both losses on every example. In classes allowing an exact fit and this change, minimizing expected alignment loss conflicts with noiseless reconstruction (Corollary~\ref{cor:risk}).

Integer and interval arithmetic certify the ten-point comparisons (Table~\ref{tab:ten}). Section~\ref{sec:observed} uses floating-point experiments to study prevalence and training.

\section{Two Losses on the Same Alignments}
For signals $a,b$, let $\mathcal P$ consist of paths from $(1,1)$ to $(|a|,|b|)$ with steps $(0,1),(1,0),(1,1)$. Both endpoints contribute to the squared cost
\[
 H_P(a,b)=\sum_{(i,j)\in P}(a_i-b_j)^2 .
\]
At temperature $\gamma>0$, write $w_P=\exp(-H_P/\gamma)$, $Z=\sum_P w_P$ and $M=\sum_P w_PH_P$. The ordinary objective $F=-\gamma\log Z$ is a soft minimum. The sharp objective $G=M/Z$ is the expected cost under path probabilities $w_P/Z$. For either objective $B$, define
\[
 (\ctr B)(a,b)=B(a,b)-\tfrac12 B(a,a)-\tfrac12 B(b,b).
\]
The divergences $D_\gamma=\ctr F$ and $S_\gamma=\ctr G$ each use three separately computed path distributions. We omit $\gamma$ when fixed. We use the full squared cost $c(r)=r^2$, where $r=a_i-b_j$. Halving the cost and $\gamma$ preserves path probabilities and halves losses and curvatures, as in the half-square convention of the \href{https://github.com/google-research/soft-dtw-divergences/blob/dcf1ae8653cb4dcfcea903470f8a58319027e9cb/sdtw_div/numba_ops.py\#L505-L545}{reference implementation} of \citet{blondel2021}.

Write $\zsc$ for subtraction of the sample mean followed by division by the population standard deviation. Standardized vectors have norm $\sqrt n$ and zero sum. At a standardized $x$, a unit tangent $v$ satisfies $\mathbf1^\top v=x^\top v=0$. The curve $q_v(t)=\zsc(x+tv)$ then has velocity $v$ at zero.

\paragraph{What centering guarantees.}
Transposing paths shows that $B$ is symmetric. At a match the two partial derivatives agree for smooth costs. The derivative of $B(b,b)$ includes both, so $\nabla_b(\ctr B)(x,b)|_{b=x}=0$. Differentiating once more cancels the pure second derivatives and gives
\[
 \partial_{22}^2(\ctr B)(x,x)[v,v]=-\partial_{12}^2B(x,x)[v,v].
\]
Thus a curve's acceleration does not affect curvature at agreement. We call a match a \emph{shared saddle} if one tangent has strictly negative curvature for both losses and another has strictly positive curvature for both.

\section{Local Minima and a Shared Saddle}\label{sec:saddle}
How far must the prediction move to beat agreement? For target $x$, every sufficiently small change raises both losses (Figure~\ref{fig:loss}B). For target $m$, the mean loss has a saddle at agreement (Figure~\ref{fig:loss}C). Arbitrarily small steps lower both losses along $v$ and raise both along $w$ (Figure~\ref{fig:loss}D).

\begin{theorem}[Local and global separation]\label{thm:saddle}
For every $n\geq10$ there are strictly increasing standardized scalar signals $x,y$ of length $n$ and a temperature $\gamma>0$ with the following properties for both losses.
\begin{enumerate}
\item With either signal as target, the exact prediction is a strict local minimum, yet predicting the other signal gives strictly negative loss.
\item With $m=\zsc(x+y)$ as target, exact prediction is a shared saddle on the standardized sphere.
\end{enumerate}
These conclusions hold simultaneously for every fixed mixture $L_\alpha=\alpha D+(1-\alpha)S$, $0\leq\alpha\leq1$. For each $n>10$ they hold at every sufficiently small $\gamma>0$ with signals that may depend on $\gamma$.
\end{theorem}

\begin{proof}
\emph{Ten-point certificate.} Take $x=\zsc(X)$, $y=\zsc(Y)$ with
\[
\begin{aligned}
 X&=(-24,-23,-18,-17,-4,4,17,18,23,24),\\
 Y&=(-24,-22,-21,-13,-8,8,13,21,22,24).
\end{aligned}
\]
Both have zero mean and variance $1734/5$ before scaling. Set $\gamma_0=5/(1734\log(811/810))\simeq2.33708$. In the integer coordinates a unit of squared cost has weight $810/811$. Write $v=(Y-X)/\|Y-X\|$ and $w=(1,-1,0,0,0,0,0,0,-1,1)/2$. Both are unit tangents at $m$.

First compare the endpoints. Every path weight is an integer power of $810/811$. Clearing denominators turns the test $Z(x,y)^2>Z(x,x)Z(y,y)$ for $D<0$ and the comparison of mean costs for $S<0$ into integer inequalities. Both hold. The scores are approximately $-3.526\times10^{-4}$ and $-1.263\times10^{-3}$, respectively.

Next we differentiate the path sums, including the moving self term, using interval arithmetic (Table~\ref{tab:ten}). Subtracting $0.01 I$ from either prediction Hessian at either endpoint leaves all pivots positive. Thus both Hessians exceed $0.01 I$ at agreement. At $m$ the two curvatures are approximately $(-0.00348,-0.01184)$ along $v$ and $(0.7921,0.8234)$ along $w$. By stationarity, the quadratic terms decide the local behavior. Thus the endpoints are strict local minima and the midpoint is a shared saddle. Small steps preserve strict order.

\emph{Extension by a limit.} For $n>10$ append $T=(\padgap,2\padgap,\ldots,(n-10)\padgap)$ to both endpoints and standardize again. Let $s_x$ be their common standard deviation before scaling. The new standardized midpoint is $\zsc((p,T))$ for $p=(x+y)/2$. The standard deviation $s_p$ of $(p,T)$ satisfies
\[
 s_p^2=s_x^2-\|x-y\|^2/(4n).
\]
Choose the common temperature $\gamma_0/s_x^2$. In raw coordinates the temperature at the midpoint is then $\gamma_0 s_p^2/s_x^2\to\gamma_0$. We separately certify the same strict curvature signs at $p$ at $\gamma_0$. As $\padgap$ grows, all paths mismatching the tail have exponentially small weights, including after two differentiations. The endpoint Hessians in raw coordinates tend to the original blocks plus $2I$ on the tail, and both zero-extended directions retain their signs at the midpoint. The temperature sweeps out all sufficiently small positive values (Appendix~\ref{app:ten}). Finally, convex combinations preserve all the strict inequalities.
\end{proof}

\paragraph{What a local check misses.}
The opposite endpoint scores slightly better than an exact match even though its RMSE is $\sqrt{7}/17\simeq0.156$. At $m$ the slope is zero and both curvatures along $v$ are negative. The loss reductions thus shrink as $t^2$ but remain strict for all sufficiently small $t\ne0$. The signs persist by continuity. We make no minimal-length claim.

\paragraph{Why can curvature be negative?}
For a unit tangent $j$, let $U_P,V_P$ be the first derivatives of the path cost in its two arguments along $j$ at a match. Differentiating the path probabilities gives
\[
 \kappa_D(j)=2\E\!\sum_{(i,k)\in P} j_i j_k+
 \gamma^{-1}\Cov(U_P,V_P).
\]
The first term holds the alignment distribution fixed. The second measures how that distribution changes with the prediction. At the ten-point midpoint $m$ along $v$ these terms are $+0.02507$ and $-0.02855$ at $\gamma_0$. The change in alignment probabilities reverses the sign (Figure~\ref{fig:loss}D, top). For fixed costs and $\beta=1/\gamma$, differentiating negative log partitions gives $\partial_\beta(\beta D_{1/\beta})=S_{1/\beta}$. Appendix~\ref{app:regimes} uses this identity to relate the two losses across temperatures. Appendix~\ref{app:map} derives the sharp curvature.

\paragraph{A kernel consequence.}
For the Gaussian global-alignment kernel $K=Z$,
\[
 D=-\frac{\gamma}{2}\log\frac{K(x,y)^2}{K(x,x)K(y,y)} .
\]
Thus $D<0$ exactly when the two-series Gram determinant is negative \citep{truthmines}. Although the Gaussian cell kernel is positive semidefinite, a path can pair different index lists on its two sides. Its product need not even be symmetric. Kernel closure under products and sums cannot justify the argument in \citet[Sec.~3.3.4]{holder2026}.

\section{Which Changes of Cost Help?}\label{sec:fixed-cost}
Write $D^c,S^c$ for a finite, nonnegative, symmetric cell cost $c(a_i,b_j)$ vanishing at equality. We first use residual costs $c(a_i-b_j)$ and scale the standardized sphere by $\epsilon$.

\begin{theorem}[Transfer across fixed costs]\label{thm:fixed-cost}
For each $n\geq10$, take $x_n,y_n,m_n$ constructed in the proof of Theorem~\ref{thm:saddle}. The strict comparisons for squared cost hold on a nondegenerate compact temperature interval $I_n\subset(0,\infty)$, with $I_{10}=[20/9,5/2]$.

Let $c$ be a fixed even residual cost, $C^2$ near zero, with $A=c''(0)/2>0$. For all sufficiently small $\epsilon>0$ and all $g\in I_n$, at $\gamma=A\epsilon^2g$ both losses retain the strict local minima at $\epsilon x_n,\epsilon y_n$, the negative cross scores and the shared saddle at $\epsilon m_n$.
\end{theorem}
\begin{proof}
For $n>10$ fix sufficiently large $\padgap$. Continuity of the scores, eigenvalues and directional curvatures gives $I_n$. Appendix~\ref{app:tencost} certifies $I_{10}$ by interval arithmetic.

Put $h_\epsilon(r)=c(\epsilon r)/(A\epsilon^2)$. On bounded intervals $h_\epsilon''=c''(\epsilon r)/A$ tends uniformly to 2. Integrating twice from zero gives convergence to $r^2$ through two derivatives. On compact sets of inputs and $g\in I_n$, path sums are finite and limiting partitions are bounded away from zero. Hence both losses converge with two derivatives, including both self terms. Dividing the scaled losses by $A\epsilon^2$ gives exactly the losses for $h_\epsilon$ at $g$. Stationarity and all strict signs persist.
\end{proof}

\paragraph{Can a vanishing quadratic term help?}

\begin{proposition}[Fixed smooth costs]\label{prop:fixed-impossible}
Let $c\not\equiv0$ be independent of temperature on a connected open Euclidean domain and $C^2$ near the diagonal. For each $n\ge10$ there are two length-$n$ signals and a temperature at which $D^c,S^c<0$. On a scalar interval both signals can be strictly increasing.
\end{proposition}

A positive quadratic term on some line lets us rescale the pair in Theorem~\ref{thm:saddle}. Otherwise a sum of high-temperature limits over pairs differing only at their ends telescopes to a negative value (Appendix~\ref{app:fixed-impossible}). Here amplitudes are unrestricted.

\paragraph{The cost in Eq.~(11) of \citet{blondel2021}.}
For $\delta=r^2/2$ their log correction uses $s=1$ in
\[
 c_s(r)=\delta+s\log(2-e^{-\delta/s}).
\]
\citet[Prop.~3]{blondel2021} assert $D^{c_1}_\gamma\geq0$ for all $\gamma>0$.

\begin{corollary}[Fixed log-augmented cost]\label{cor:fixed-log}
For every $n\ge10$ and every sufficiently small $\gamma>0$, two strictly increasing length-$n$ signals have $D^{c_1}_\gamma,S^{c_1}_\gamma<0$.
\end{corollary}
\begin{proof}
Since $c_1$ is analytic with $c_1(r)=r^2+O(r^4)$, apply Theorem~\ref{thm:fixed-cost} with $A=1$, fixed $g\in I_n$ and $\epsilon=\sqrt{\gamma/g}$.
\end{proof}
For the pair $(x/10,y/10)$ at $\gamma_0/100$, Appendix~\ref{app:tencost} certifies $(D^{c_1},S^{c_1})\simeq(-1.67307,-8.13097)\,10^{-6}$. For $n>10$ a common tail also permits unit variance at every sufficiently small $\gamma$ with signals depending on $\gamma$ (Appendix~\ref{app:low}).

\paragraph{Matching the internal scale.}
The guarantee for $c_1$ holds at $\gamma=1$. Setting $s=\gamma$ extends it to any temperature. With $u=e^{-\delta/\gamma}$, the cell weight $k=u/(2-u)=\sum_{j\ge1}2^{-j}u^j$ and $k/(1+k)=u/2$ are positive semidefinite kernels. Thus $D^{c_\gamma}_\gamma\ge0$ \citep{cuturi2007,cuturi2011,blondel2021}. On the same ten-point pair at $\gamma_0/100$ it is about $+8.443\times10^{-5}$. The scalar absolute cost also guarantees $D\ge0$. In Section~\ref{sec:observed} we use the matched cost with $\delta=r^2$.

\paragraph{Can a cost protect the sharp loss?}
Allow the cost to depend on temperature, even without smoothness.

\begin{theorem}[No universal sharp guarantee]\label{thm:sharp-impossible}
Fix $\gamma>0$ and a cell cost $c$ independent of length. For any two symbols with mismatch cost $d>0$ and every sufficiently large $n$, some length-$n$ signal $X$ on these symbols and its reversal $Y$ satisfy $S^c_\gamma(X,Y)<0$. For even $n$ each symbol occurs $n/2$ times. Thus only $c\equiv0$ guarantees $S^c_\gamma\ge0$ on all equal-length pairs.
\end{theorem}

Block imbalance cuts expected mismatches at an outlier to first order, with second-order boundary effects (Appendix~\ref{app:sharp-proof}). Independently of this construction, we found by search a balanced 128-point binary pair with $D>0>S$ throughout $\gamma\in[1.5,2]$ for squared cost. At $\gamma=2$ with matched log cost ($\delta=r^2$), its expected cross cost is $3.25\%$ below its self cost.

These results reveal a fundamental difference between the two divergences: while an appropriate temperature-dependent ground cost can restore nonnegativity for the ordinary divergence, no nontrivial length-independent ground cost can provide a universal guarantee for the sharp divergence.

\section{When Parameters Are Shared}\label{sec:readout}
Return to the shared saddle. Let $f_V(u)=\zsc(V\phi(u))$ with fixed features and a free matrix $V$. Under Theorem~\ref{thm:fixed-cost}, scale both signals by $\epsilon$ and divide losses by $A\epsilon^2$.

\paragraph{Switching the endpoints.}
For an exact fit to both endpoints let $v=(y_n-x_n)/\|y_n-x_n\|$. Their norms agree, so the reflection $R_v=I-2vv^\top$ interchanges them. It fixes $\mathbf1$ and commutes with $\zsc$. Replacing $V$ by $R_vV$ therefore swaps every prediction. This rank-one update crosses the local barrier and lowers both losses at every input.

\paragraph{Moving near the midpoint.}
Can one small update improve every fit in a continuum of targets?

\begin{theorem}[A shared saddle at every exact fit]\label{thm:readout}
For each $n\geq10$ take $m_n,I_n$ from Theorem~\ref{thm:fixed-cost}. There is a radius $a_n>0$ such that for targets
\[
 x(u)=\zsc(m_n+r(u)),\quad
 r(u)\perp\{\mathbf1,m_n\},\quad \|r(u)\|\le a_n,
\]
every exact fit admits one shared rank-one direction decreasing both losses at every input and another increasing both. This holds for all sufficiently small nonzero steps of either sign and preserves strict order. It holds throughout $I_n$ for squared cost and under the scaling of Theorem~\ref{thm:fixed-cost} for sufficiently small $\epsilon$.
\end{theorem}
\begin{proof}
At an exact fit $V\phi(u)=\mu(u)\mathbf1+s(u)(m_n+r(u))$ with $s(u)>0$. Thus $m_n^\top V\phi(u)/n=s(u)$. For $j=v,w$, extended by zeros as needed, put
\[
 \Delta_j=j\,m_n^\top V/n.
\]
This single matrix gives, simultaneously at every input,
\[
 f_{V+h\Delta_j}(u)=\zsc(m_n+r(u)+hj).
\]
At $r=0,h=0$ the second derivatives in $h$ have strict opposite signs for $v,w$, uniformly in $g$. By continuity, including the square limit at $\epsilon=0$, they remain bounded away from zero with those signs on a sufficiently small closed neighborhood. Shrink it to preserve all adjacent gaps. Integrating twice from the stationary match proves the claim.
\end{proof}

Appendix~\ref{app:network} gives the dimensions of the parameter subspaces for finite samples.

\begin{corollary}[Noiseless reconstruction risk]\label{cor:risk}
Fix a cost, temperature and targets as in Theorem~\ref{thm:readout}. Let $\mathbb P$ be an input law and $V$ an exact fit, so $f_V=x$ almost surely under $\mathbb P$. Take any class $\mathcal F$ of measurable standardized predictors containing $f_{V+h\Delta_v}$ for all sufficiently small $|h|$, including $h=0$. For fixed $\alpha\in[0,1]$ define
\[
 R(f)=\E_{\mathbb P} L_\alpha(x(u),f(u)),\qquad R_*=\inf_{f\in\mathcal F}R(f).
\]
Then $R_*<0$ and every sequence $(f_k)\subset\mathcal F$ with $R(f_k)\to R_*$ satisfies
\[
 \liminf_k\E_{\mathbb P}\|f_k(u)-x(u)\|^2/n>0 .
\]
\end{corollary}
\begin{proof}
Fix a sufficiently small $h\ne0$. The uniform curvature bound gives $R_*\le R(f_{V+h\Delta_v})\le-\delta$ for some $\delta>0$. At a match the loss and gradient vanish. A Hessian bound $K$ on the closed ball of radius $\sqrt n$ gives $|R(f)|\le K\E_{\mathbb P}\|f(u)-x(u)\|^2/2$. Thus the lower limit is at least $2\delta/(nK)$.
\end{proof}

\paragraph{Certified steps at ten points.}
Appendix~\ref{app:network} bounds finite steps by interval arithmetic. For targets on the prediction curve $\zsc(m+av)$ in Figure~\ref{fig:loss}D (top) with $|a|\le0.02$, either step $h=\pm0.08$ along $\Delta_v$ lowers both losses throughout $I_{10}$ under squared cost. Predictions remain strictly increasing with root mean squared error (RMSE) above $0.0252$.

Now vary the target orthogonally to $v$. Put
\[
 q=(m^2-\mathbf1)/\|m^2-\mathbf1\|,\qquad x_a=\zsc(m+aq)
\]
with componentwise square. For all $|a|\le0.2$ and $g\in I_{10}$ the two curvatures in $h$ along $\Delta_v$ are below $-0.0022$ and $-0.005$ respectively, while both exceed $0.78$ along $\Delta_w$. The step $h=-0.10$ along $\Delta_v$ changes $V$ by at most $3.17\%$ in relative Frobenius norm. Its scores satisfy $D<-6\cdot10^{-6}$ and $S<-21\cdot10^{-6}$ uniformly. For any law on this family, if $\mathcal F$ admits this step from an exact fit,
\[
  R_*\le -[6\alpha+21(1-\alpha)]\,10^{-6}.
\]
This step gives RMSE above $0.0315$. For sequences approaching $R_*$, the limit inferior of RMSE is at least a smaller, conservative constant (Appendix~\ref{app:risk-constant}). Appendix~\ref{app:network} also certifies a finite improvement under $c_1$ over the same shapes and $g$ for $0<\epsilon\le0.1$.

\section{How Much Squared Error Is Enough?}\label{sec:structure}
How large a penalty removes common descent? Write $H_D,H_S$ for the tangent Hessians in an orthonormal basis, $n\ge3$.

\paragraph{A test for shared directions.}
For symmetric $A,B$ let
\[
 \eta(A,B)=\max_{0\leq u\leq1}\lambda_{\min}(uA+(1-u)B).
\]
The following test applies Yuan's lemma on two quadratic forms \citep{yuan1990,chen1999}.
\begin{proposition}[Common directions at fixed temperature]\label{prop:test}
A common strict negative direction exists exactly when $\eta(H_D,H_S)<0$. A shared saddle with strict curvature in each sense exists exactly when also $\eta(-H_D,-H_S)<0$.
\end{proposition}
Appendix~\ref{app:map} proves the identity behind the test. The quantity $\eta(A,B)$ is the minimum over unit $v$ of $\max\{v^\top Av,v^\top Bv\}$. A tested unit vector therefore bounds it from above, and any convex mixture bounds it from below. Section~\ref{sec:observed} uses both bounds.

\paragraph{Can the mixing weight adapt to the prediction?}
Consider any weight $a(y)\in[0,1]$, even a rule choosing the larger loss.

\begin{corollary}[Penalty threshold]\label{cor:threshold}
Fix a standardized target $x$ and temperature with $\eta=\eta(H_D,H_S)<0$. On the standardized prediction manifold consider
\[
 \begin{aligned}
 L(y)={}&a(y)D_\gamma(x,y)+(1-a(y))S_\gamma(x,y)\\
        &+\lambda\|y-x\|^2 .
\end{aligned}
\]
Let $\rho=-\eta/2$. For $0\leq\lambda<\rho$, agreement is not a local minimum for \emph{any} mixing rule. For $\lambda>\rho$, some \emph{constant} weight makes agreement a strict local minimum.
\end{corollary}
\begin{proof}
By the minimax identity, some unit tangent $v$ has both curvatures at most $\eta$. Along $\zsc(x+tv)$ each loss is at most $\eta t^2/2+o(t^2)$ and the squared distance is $t^2+o(t^2)$. Any convex combination obeys the same upper bound on the losses, even for discontinuous weights. Adding the penalty gives a negative value for all sufficiently small nonzero $t$ when $\lambda<\rho$. Conversely, a constant maximizer in the definition of $\eta$ gives a tangent Hessian with smallest eigenvalue $\eta+2\lambda>0$ when $\lambda>\rho$. Stationarity gives the claim.
\end{proof}

Second derivatives need not decide equality. For a single loss with minimum curvature $h<0$, the threshold is $-h/2$. Using mean squared error in place of the sum multiplies the required coefficient by $n$.

\paragraph{Local control can leave a global error.}
At the endpoints of our ten-point example both Hessians are already positive definite. Yet $\|x-y\|^2=70/289$, so even the larger of the two losses at $(x,y)$ plus $0.00145\|x-y\|^2$ is below $-1.37\times10^{-6}$. Thus every mixing rule still favors the other endpoint at this penalty or below. The distinction persists in the length extension (Appendix~\ref{app:ten}).

\paragraph{How does temperature affect descent?}
For a fixed target with distinct neighbors, the two prediction Hessians are positive definite at sufficiently low and sufficiently high temperatures (Proposition~\ref{prop:limits} in Appendix~\ref{app:regimes}). Common descent is therefore confined to intermediate temperatures. The next section tests how often it occurs as we vary the temperature and the target.

\section{From Curvature to Reconstruction Error}\label{sec:observed}

\begin{figure*}[t]
\centering\includegraphics[width=.98\textwidth]{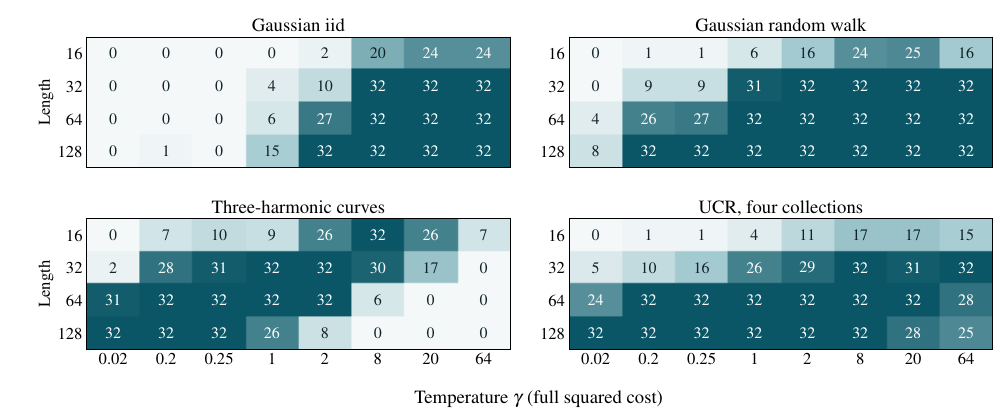}
\caption{At $n=128$ and $\gamma=8$, all 32 white-noise signals and all 32 walks met the shared saddle criterion, but no smooth curves did. Cells reuse 32 standardized signals per family. Longer noise and walk prefixes extend the observation period. Smooth and UCR signals vary in resolution. Both curvatures must be below $-10^{-6}$ on one tangent and above $10^{-6}$ on another.}
\label{fig:map}
\end{figure*}

\begin{figure*}[t]
\centering\includegraphics[width=.96\textwidth]{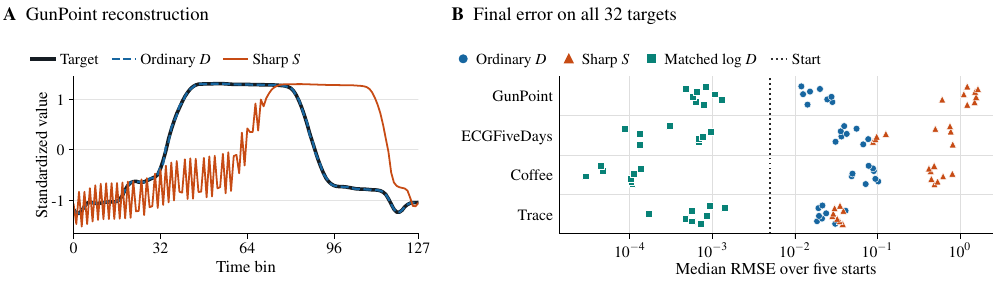}
\caption{In direct output optimization, median final RMSE was at least $0.10$ on 21 of 32 UCR targets for sharp $S$, one for ordinary $D$ and none for matched log $D$. We chose $n=128$, $\gamma=1$ after detecting saddles on all 32 targets. \textbf{A} The median-error sharp fit shifts the falling edge of the first GunPoint record. \textbf{B} Each point shows the median over five BFGS starts for one target and loss. The dotted line marks the initial RMSE of $0.005$.}
\label{fig:ucr}
\end{figure*}

We use floating-point tests to estimate saddle frequencies, then optimize individual predictions and train a shared network to measure departures from accurate fits.

\subsection{Which Signals Have a Shared Saddle?}
We compared Gaussian white noise, Gaussian walks, smooth random curves and UCR records~\citep{dau2019}. We used four lengths and eight temperatures, standardizing each target to unit variance. Proposition~\ref{prop:test} tests unit directions for both signs at a margin of $10^{-6}$ and supplies eigenvalue bounds for the remaining cases (Appendix~\ref{app:map-comparison}).

At length 128 and $\gamma=8$, we detected a saddle on all 32 white-noise signals and all 32 walks, but on none of the smooth curves (Figure~\ref{fig:map}). At least four smooth curves still showed a shared saddle with a smaller margin. Across the grid, \DetectTotal{} of 4,096 cases met the threshold. Increasing it to $10^{-3}$ retained \DetectHigh{}, with \UnresolvedHigh{} unresolved. Median descent depths across families were \RelDepthLow--\RelDepthHigh\% of the larger Hessian spectral norm (Table~\ref{tab:threshold}).

The mean squared increment $\overline{\Delta^2}$ helps explain the onset. For $\gamma/\overline{\Delta^2}\leq10^{-0.5}$, only \EffLowSynthetic{} synthetic cases met the threshold, compared with \EffLowUcr{} UCR cases. At ratios above $10^{2.5}$, detections persisted for walks (98/103) but declined for smooth curves (31/309). This ratio captures only part of the dependence on shape (Table~\ref{tab:efftemp}).

We also detected shared saddles in mouse V1 firing rates, human acceleration, electrocardiograms and hydraulic pressure signals (Table~\ref{tab:field}). At $\gamma=2$, interval arithmetic certified a common descent direction and a common ascent direction on one recorded target from each source (Appendix~\ref{app:field}).

\begin{figure*}[t]
\centering\includegraphics[width=.995\textwidth]{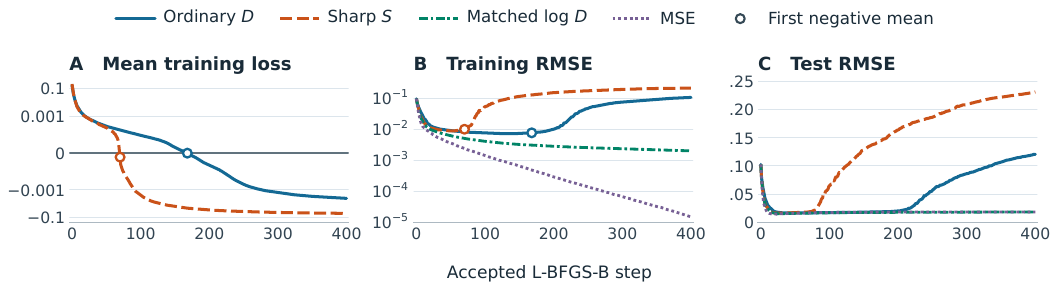}
\caption{In HAR deblurring (setting chosen after a pilot), training RMSE for $D$ and $S$ was lowest before loss turned negative. Training and test errors then rose. Both controls ended near $0.018$ test RMSE. Curves show pointwise medians over three L-BFGS-B starts (width 192, $\gamma=2$). Circles mark the first loss below $-10^{-8}$. \textbf{A} uses a symmetric log scale, linear within $\pm10^{-5}$. \textbf{B} uses a log scale.}\label{fig:shared}
\end{figure*}

\subsection{How Far Can the Output Move?}\label{sec:ucr}
We chose the $n=128$, $\gamma=1$ UCR cell for an exploratory follow-up after detecting saddles on all 32 targets. Each collection (GunPoint, ECGFiveDays, Coffee and Trace) contributed eight training records. Among the 112 within-collection pairs of distinct records, neither loss was negative. We then fixed each target and optimized all 128 predicted values directly, with no parameters shared across records.

We used five Gaussian tangent perturbations per target at RMSE $0.005$. From each start we minimized $D$, $S$ and matched log $D$ separately, standardizing every prediction. We recorded final RMSE regardless of loss sign.

For sharp $S$, median RMSE rose from $0.005$ to $0.488$ with BFGS and to $0.483$ with \mbox{L-BFGS-B}. We took medians over starts, then over targets. With either solver, median RMSE reached $0.10$ or more on 21 of 32 targets for $S$, one for $D$ and none for matched log $D$.

BFGS gave medians of $0.033$ for $D$ and $0.00056$ for matched log $D$ (Figures~\ref{fig:ucr} and~\ref{fig:ucr_examples}). All 160 starts had positive loss for each objective. Every $D$ and $S$ fit fell below $-10^{-10}$. All BFGS runs hit a precision or iteration limit, with final projected gradients below $10^{-6}$ in infinity norm (Appendix~\ref{app:ucr}).

\paragraph{Does the local penalty work from a finite start?}
For each target, we chose the constant mixture maximizing the minimum tangent curvature and estimated $\rho$ from Corollary~\ref{cor:threshold}. At $\lambda=\rho/2$ all 160 fits from the same starts beat agreement, with median RMSE $0.0172$. At $2\rho$, every fit returned within RMSE $2.3\times10^{-5}$ of its target. Across five penalty conditions, BFGS reported success on only 42 of 800 fits. All passed the endpoint checks in Appendix~\ref{app:penalties}. The threshold guarantees local stability. The observed return distances also depend on initialization and optimization.

\subsection{Can a Shared Predictor Approach and Then Leave?}
We next trained a single residual network to undo a known blur on accelerometer windows from UCI~HAR~\mbox{\citep{uci}}. Each input was a standardized 24-bin signal convolved with $(0.08,0.84,0.08)$ and standardized again. This blur is invertible, so perfect reconstruction is possible in principle. We trained all weights from random initialization, without using any constructed solution or curvature direction. We used six windows per person, with 21 people for training and nine others for testing (Appendix~\ref{app:shared}).

Figure~\ref{fig:shared} shows three fresh L-BFGS-B starts in a setting chosen after a pilot. For both $D$ and $S$, median training RMSE reached its minimum before the median loss turned negative. By step 400, median training RMSE had risen from $0.0072$ (step 134) to $0.106$ for $D$ and from $0.0088$ (step 51) to $0.212$ for $S$. All six squared-cost runs reached the iteration limit with negative loss. Averaging the final training loss over 126 windows and taking the median across starts gave $-0.00425$ for~$D$ and $-0.05206$ for~$S$. Median test RMSE was $0.121$ and $0.231$, respectively, versus $0.018$ for both matched log $D$ and MSE.

After 400 epochs of Adam, median training RMSE was $0.0067$ for $D$ and $0.115$ for $S$. In the Adam pilot with $D$, strict departures rose from $0/3$ at 400 epochs to $2/3$ at 1,600 and median test RMSE from $0.014$ to $0.046$ (Appendix~\ref{app:shared}).

\paragraph{How well did curvature predict this behavior?}
We varied hidden width (23 to 192), training cohort (7, 14 or 21 people) and optimizer (L-BFGS-B or Adam) at $\gamma=2$. A strict departure required training RMSE to fall to at most $0.01$ and below $90\%$ of its initial value, then finish at least $0.01$ above its minimum and at least $0.02$. Mean per-window loss had to start nonnegative and finish below $-10^{-8}$. Only 29 of 252 squared-cost fits met all criteria, although 177 ended negative.

Before training we predicted departure for both losses when a constructed numerical fit admitted common negative parameter curvature. Across 84 conditions, a majority of three seeds departed in 9 of 52 predicted positives and 0 of 32 predicted negatives. The 43 errors in 84 comparisons exceeded our predeclared limit of one third, so we stopped expanding the grid. With seven training subjects, 81 of 84 fits ended negative and none reached RMSE $0.01$. In paired runs, both losses produced a strict departure from the same initialization in 6 of 63 L-BFGS-B pairs and no Adam pairs. Curvature at a fit says little about reaching it.

\section{Related Work}
\paragraph{Alignment kernels.}
\citet{cuturi2007} gave a sufficient condition for a positive semidefinite global-alignment kernel. \citet{cuturi2011} reported numerical evidence that the Gaussian local kernel fails geometric divisibility and proposed a modified kernel. For Gaussian $k$, \citet[Appendix~B.5]{blondel2021} prove by Fourier analysis that $k/(1+k)$ is not positive definite. This rules out one sufficient condition. Their separate numerical search found no negative quadratic form for the global-alignment kernel. Related recursive edit kernels use other conditions \citep{marteau2015}.

\citet{truthmines} proved that positive semidefiniteness of $k/(1+k)$ is also necessary for the global alignment kernel to be positive semidefinite on all nonempty words. The four-word Gaussian counterexample has an indefinite Gram matrix despite all six $2\times2$ principal minors being positive. Our negative ordinary score violates the two-series inequality directly. The local and global distinction in Theorem~\ref{thm:saddle} needs separate information about the prediction Hessian.

\paragraph{Alignment in learning.}
\citet{cuturi2017} use soft-DTW as a differentiable training loss. The shape term in DILATE \citep[Eq.~2]{leguen2019} uses this uncentered objective alongside a timing penalty. Our counterexamples concern the two self-corrected objectives of \citet{blondel2021}. In seismic interpolation, \citet[Sec.~2.4, Eqs.~12--13]{xu2026} combine MSE on observed traces with the ordinary divergence between each interpolated trace and its two observed neighbors. The aim is to maintain continuity across traces, so an exact match to either neighbor need not be optimal.

\paragraph{Centering.}
Sinkhorn divergences also subtract self-costs. Their nonnegativity proof uses properties of regularized transport and the underlying kernel \citep{feydy2019}. In soft-DTW, a time index can occur in several cells of one path. Appendix~\ref{app:map} shows how changing path probabilities can reverse the sign of curvature.

\section{Discussion}\label{sec:discussion}
For an alignment loss with a global minimum at agreement, ordinary divergence with the matched log cost is one option. With the same cost, sharp divergence can prefer a different signal even at seven points (Appendix~\ref{app:matched-example}). Theorem~\ref{thm:sharp-impossible} explains why changing the cell cost alone cannot protect sharp divergence across lengths. The length threshold depends on $d/\gamma$. These are global comparisons. For squared cost, Theorem~\ref{thm:saddle} also shows common descent arbitrarily close to agreement.

\paragraph{From a pair to expected loss.}
The quadratic family in Section~\ref{sec:readout} needs only $\phi(u)=(1,a(u))^\top$ and $V=[m\ q]$. A shared step lowers both losses at every input with RMSE above $0.0315$. For classes admitting small readout changes, Corollary~\ref{cor:risk} rules out vanishing reconstruction error as risk approaches its infimum. The smaller quantitative lower bound uses a conservative Hessian bound over all standardized predictions (Appendix~\ref{app:risk-constant}).

\paragraph{What survives a change of scale?}
For squared cost, scaling the signals by $s>0$ and temperature by $s^2$ multiplies both losses by $s^2$ while preserving their signs. In Theorem~\ref{thm:fixed-cost}, the loss gaps between endpoints and exact matches shrink quadratically with amplitude at fixed $g$. Padding can shrink the prefix gaps even at unit variance. In Appendix~\ref{app:low}, if the class admits the specified step at each temperature, the risk infimum is $-\Theta(\gamma)$ and predictors within $o(\gamma)$ of it have RMSE of order $\sqrt\gamma$.

\paragraph{Limits of the learning claim.}
For a smooth finite-sample model at an exact fit with output Jacobians $J_i$ and loss Hessians $H_i$, the parameter Hessian is the average of $J_i^\top H_iJ_i$. In a shared seven-tap HAR filter, 19 individual sharp-loss filter Hessians had a negative direction at $\gamma=8$, but the average was positive definite after removing scale (Appendix~\ref{app:filter}). Theorem~\ref{thm:readout} gives a sufficient condition for common descent in a particular readout class. How far a trained model moves is an empirical question. The HAR residual network sometimes moved away from a near fit. These runs do not establish that it followed the direction constructed at an exact fit.

\paragraph{What to do when training loss turns negative.}
Once the mean training loss turns negative, an exact fit would increase it. In a separate study of dense networks, stopping at the first sign change improved test RMSE over the final epoch whenever the rule triggered. The warning usually came after training RMSE had reached its minimum. In most runs, selecting checkpoints by validation RMSE gave lower test RMSE than the sign rule (Appendix~\ref{app:checkpoints}). We therefore recommend validation RMSE for faithful reconstruction.

If shifts are acceptable, a larger RMSE may still preserve the feature of interest. In that case the validation criterion should measure the feature that matters to the application.

More broadly, our findings highlight the importance of distinguishing successful loss minimization from successful reconstruction when designing and evaluating alignment-based learning objectives.

\clearpage
\section*{Impact Statement}
Time-series alignment losses can influence which reconstruction is retained for later analysis. The distinction between a lower training loss and a closer reconstruction matters when a recovered trace is used to measure timing or amplitude. Our measured examples concern signal reconstruction and support no clinical conclusions.

\section*{AI Disclosure Statement}
We used generative AI to help formulate the research question, review the literature, develop proofs and counterexamples, write code, conduct and analyze experiments, and prepare the manuscript. We also used AI for some numerical cross-checks. The authors reviewed and verified the mathematical arguments and experimental findings and take full responsibility for the entire submission.

\clearpage
\appendix
\onecolumn
\section*{Guide to the Appendices}
To reproduce the negative scores and the shared descent and ascent directions, start with the one-page Python example in Appendix~\ref{app:standalone}. It uses only the standard library. For the proof of Theorem~\ref{thm:saddle}, Table~\ref{tab:ten} supplies the numerical input. The rows for $x,y,m$ settle the ten-point case and those for $p$ support the limit for $n>10$. This proof requires no interpolation.

\begin{center}
\small
\begin{tabular}{@{}p{.32\linewidth}@{\hspace{.02\linewidth}}p{.66\linewidth}@{}}
\toprule
\textbf{Claim or question} & \textbf{Where to find the argument or evidence}\\
\midrule
Ten-point construction and padding & Appendix~\ref{app:ten}, Table~\ref{tab:ten}. Integer comparisons, interval bounds and a limit.\\
Fixed costs and the log correction & Theorem~\ref{thm:fixed-cost}, Corollary~\ref{cor:fixed-log} and Appendix~\ref{app:tencost}. Temperature and amplitude ranges, interpolation and Bernstein bounds.\\
Shared predictors and risk & Theorem~\ref{thm:readout}, Corollary~\ref{cor:risk} and Appendix~\ref{app:network}. Finite steps and a risk bound.\\
Fixed amplitude at low temperature & Appendix~\ref{app:low}. Padded targets and the eleven-point example.\\
Temperature limits and curvature & Appendices~\ref{app:regimes} and~\ref{app:map}. Limiting Hessians, temperature transfer and common directions.\\
Recorded signals & Appendix~\ref{app:field}, Tables~\ref{tab:field} and~\ref{tab:field-cert}. Detection counts and four certified examples.\\
Optimization and training & Appendices~\ref{app:ucr} and~\ref{app:shared}. Free outputs on UCR and shared predictors on HAR.\\
Directional tests and thresholds & Appendix~\ref{app:map-comparison}, Tables~\ref{tab:threshold} and~\ref{tab:efftemp}. Sensitivity of the detection counts.\\
Limits of fixed smooth costs & Proposition~\ref{prop:fixed-impossible} and Appendix~\ref{app:fixed-impossible}. Two cases for the diagonal quadratic term.\\
Limits of sharp divergence & Theorem~\ref{thm:sharp-impossible} and Appendix~\ref{app:sharp-proof}. Binary reversals and the 128- and seven-point examples.\\
Standalone numerical check & Appendix~\ref{app:standalone}. Python code and expected values for the ten-point construction.\\
\bottomrule
\end{tabular}
\end{center}

\section{Local and Global Optimality at the Endpoints and Midpoint}\label{app:ten}

\paragraph{Selection and notation.}
We searched over strictly increasing integer pairs with reversal antisymmetry and equal squared norms. Among the trial weights $q=N/(N+1)$ giving two negative scores for this pair ($N=720,810,900$), we chose $810$ to maximize the smaller reduction. We then checked the endpoint Hessians and the midpoint. This search gives an existence result and leaves the shortest possible length open.

Use $X,Y,x,y,m,v,w$ and $\gamma_0$ from Theorem~\ref{thm:saddle}. Let $p=(x+y)/2$ be the arithmetic midpoint, so $m=\zsc(p)$. For $L=D,S$ write
\[
 H_L(a)=\nabla_b^2 L_{\gamma_0}(a,b)\big|_{b=a},\qquad
 K_L(a,u)=u^\top H_L(a)u.
\]
Both prediction gradients vanish at agreement. Indeed symmetry gives equal partial derivatives for each uncentered score, so half the derivative of its moving self term cancels the cross derivative. Hence the second derivative along any smooth prediction curve through $a$ equals $K_L(a,u)$ for its initial velocity $u$. In particular, $v,w$ have zero sum and are orthogonal to $X+Y$, so $\zsc(m+tu)$ has velocity $u$ for $u=v,w$.

\begin{table}[H]
\centering
\caption{At $\gamma_0$ both losses have strict local minima at the two exact endpoint fits, negative cross scores and a shared saddle at $m$. Each pivot row encloses the smallest of ten Schur pivots of $H_L(a)-0.01 I$ in coordinate order, proving $H_L(a)\succ0.01 I$. The last row adds $0.00145\|y-x\|^2$. All bounds round outwards.}\label{tab:ten}
\begin{tabular}{@{}lcc@{}}\toprule
Quantity & Ordinary $D$ & Sharp $S$\\\midrule
$L_{\gamma_0}(x,y)$ & $[-0.000352585,-0.000352584]$ & $[-0.001262951,-0.001262950]$\\
Minimum pivot at $x$ & $[0.134591057,0.134591058]$ & $[0.157148274,0.157148275]$\\
Minimum pivot at $y$ & $[0.189591876,0.189591877]$ & $[0.224193193,0.224193194]$\\
$K_L(m,v)$ & $[-0.003478537,-0.003478536]$ & $[-0.011841702,-0.011841701]$\\
$K_L(m,w)$ & $[0.792103938,0.792103939]$ & $[0.823415559,0.823415560]$\\
$K_L(p,v)$ & $[-0.003426602,-0.003426601]$ & $[-0.012162566,-0.012162565]$\\
$K_L(p,w)$ & $[0.791913832,0.791913833]$ & $[0.823201222,0.823201223]$\\
Penalized loss at $(x,y)$ & $[-0.000001374,-0.000001373]$ & $[-0.000911740,-0.000911739]$\\\bottomrule
\end{tabular}
\end{table}

\paragraph{Cost units and exact signs.}
A common translation preserves the losses. Scaling both signals by $s>0$ and $\gamma$ by $s^2$ multiplies each loss by $s^2$ and leaves the prediction Hessian unchanged. Set $b=\log(811/810)$ and $V=1734/5$. Both $X$ and $Y$ sum to zero and have squared norm $3468$, so $x=X/\sqrt V$, $y=Y/\sqrt V$ and $1/\gamma_0=bV$. Thus the inverse temperature on the integer endpoints is $b$. On the integer vector $X+Y$ the inverse temperatures for $m$ and $p$ are respectively
\[
 \frac{10bV}{\|X+Y\|^2}\quad\text{and}\quad\frac b4.
\]
The two midpoint calculations serve different parts of the proof below.

At inverse temperature $b$ an integer path cost $h$ gives weight $(810/811)^h$. Let $(Z,M)$ denote the partition sum and its cost moment, with $M/Z=\E[H_P]$. For a cell cost $c$ and predecessor sums $P_Z,P_M$, the update is
\[
 (Z,M)=e^{-bc}(P_Z,P_M+cP_Z).
\]
Start with $(1,0)$ at the virtual origin and zeros elsewhere on the border. For integer evaluation, bring predecessor numerators to a common denominator $811^k$ using the largest exponent. The update multiplies the two new numerators by $810^c$ and raises the denominator exponent to $k+c$. Write $(Z,M),(Z_x,M_x),(Z_y,M_y)$ for the final cross and two self pairs. After clearing denominators the verifier checks
\begin{align*}
 Z^2 &> Z_x Z_y,\\
 2 M Z_x Z_y &< Z (M_x Z_y+M_y Z_x).
\end{align*}
These inequalities imply $D_{\gamma_0}(x,y)<0$ and $S_{\gamma_0}(x,y)<0$, respectively.

\paragraph{Interval derivatives.}
A second calculation carries the coefficients of $1,t,t^2$ through the same path recurrence. If inverse temperature times cell cost has coefficients $(h,i,j)$, the weight has coefficients $e^{-h}(1,-i,i^2/2-j)$. For final triples $(Z_0,Z_1,Z_2)$ and $(M_0,M_1,M_2)$ set $g=M_0/Z_0$. The uncentered second derivatives at inverse temperature $\beta$ are
\begin{align*}
 F'' &= \big[(Z_1/Z_0)^2-2Z_2/Z_0\big]/\beta,\\
 G'' &= \frac{2}{Z_0}\left(M_2-gZ_2-\frac{Z_1(M_1-gZ_1)}{Z_0}\right).
\end{align*}
For any length $n$, take a standardized target $a$ and a unit tangent $u$. Along the line $a+tu$ the cross and moving self residuals are $a_i-a_j-tu_j$ and $a_i-a_j+t(u_i-u_j)$, respectively. We subtract half the second derivative on the self grid from the one on the cross grid. Since the centered gradient vanishes at agreement, this also gives the curvature along $\zsc(a+tu)$. For the ten-point calculation we use integer multiples of the directions and divide by their squared norms.

The verifier rounds every operation outward to multiples of $2^{-200}$. For the two logarithms, $\log(1+u)$ with $0\le u\le 1/2$, the alternating sums through terms 32 and 33 give lower and upper bounds. For each exponential, put $r=h/2^{72}$. The verifier checks $0\le r<1$ and squares the enclosure $[1-r,1/(1+r)]$ for $e^{-r}$ exactly 72 times. Divisions require positive denominator intervals.

At each endpoint $a$, polarize $K_L(a,u)-0.01\|u\|^2$ on the coordinate vectors of $\RR^{10}$ and their pairwise sums. At each elimination step with leading pivot $d$, column below it $f$ and remaining block $B$, replace $B$ by $B-ff^\top/d$. Every pivot interval is strictly positive (Table~\ref{tab:ten}). Completing the square at each step proves positive definiteness in the entire prediction space.

\paragraph{Consequences at length ten.}
Both endpoints are strict local minima at their own matches, and each scores below zero against the other. In fact $\|y-x\|^2=84/V=70/289$. Table~\ref{tab:ten} shows that the other endpoint still beats agreement after adding $\lambda\|y-x\|^2$ for every $0\le\lambda\le0.00145$. This gives a lower bound on the penalty required for global optimality when the penalty uses the sum of squares. At $m$, Taylor expansion gives strict descent along $v$ and strict ascent along $w$ for either sign of a sufficiently small step. Strict order persists under these small perturbations. Each comparison holds for every convex mixture, even if its weight depends on the prediction. The curvature statements for the mixtures use constant weights.

\paragraph{Preserving the standardized midpoint at every length.}
Fix $n>10$, append $T=(\padgap,2\padgap,\ldots,(n-10)\padgap)$ and set $x_n=\zsc((x,T))$, $y_n=\zsc((y,T))$. The two concatenations have a common mean and standard deviation $s_x$. Consequently their standardized midpoint is exactly
\[
 m_n=\zsc(x_n+y_n)=\zsc((p,T)).
\]
Let $s_p$ be the standard deviation of $(p,T)$ and $C_n>0$ the population variance of the vector with ten zeros followed by $1,\ldots,n-10$. Since $x,y$ have zero mean and norm $\sqrt{10}$,
\[
 s_x^2=10/n+C_n\padgap^2,\qquad
 s_p^2=s_x^2-\frac{\|x-y\|^2}{4n}.
\]
Choose one temperature $\gamma_n=\gamma_0/s_x^2$ for all three standardized targets. In the unstandardized coordinates the endpoint temperature is $\gamma_0$ and the midpoint temperature is $\gamma_0s_p^2/s_x^2\to\gamma_0$. This explains the need for the separate bounds at $p$.

As $\padgap\to\infty$, every path that fails to match the appended entries diagonally incurs a residual of magnitude at least $\padgap-O(1)$. Uniformly on bounded perturbations and a compact positive temperature interval around $\gamma_0$, the path's mass, its cost moment and their first two derivatives are bounded by a polynomial in $\padgap$ times $\exp(-c\padgap^2)$ for some $c>0$. There are finitely many paths. Every surviving path consists of a complete prefix path followed by the same diagonal tail. Its extra cost is the squared distance between the two tails. This cost adds to both uncentered objectives and vanishes on each self grid. The surviving partition sums stay bounded away from zero. Hence the centered losses converge through two derivatives to the prefix losses plus the squared tail distance, in coordinates relative to the appended entries.

The endpoint Hessians thus converge before standardization to $H_L(x)\oplus 2I$ and $H_L(y)\oplus 2I$. At the midpoint the zero extensions of $v,w$ remain tangent to $m_n$, and the curvatures tend to those at $p$. Standardization preserves these Hessian signs. The endpoint losses and the penalty both scale by $s_x^{-2}$, so the strict penalized comparison also persists for all sufficiently large $\padgap$. All three signals are then strictly increasing. As $\padgap$ increases, $\gamma_n$ decreases continuously to zero, covering every sufficiently small positive temperature for this fixed $n$ with targets chosen accordingly.

\section{Fixed Costs on the Ten-Point Arc}\label{app:tencost}

\paragraph{What the certificate covers.}
For Corollary~\ref{cor:fixed-log} use $x,y,m,v,w$ of Theorem~\ref{thm:saddle}. Evaluate the cost $c_s$ of Section~\ref{sec:fixed-cost} on signals multiplied by $\epsilon$, at $\gamma=\epsilon^2g$. Write $\beta=1/g$, $\rho=\epsilon^2/s$ and $d=r^2/2$. Dividing costs and losses by $\epsilon^2$ gives the cell cost
\[
 f_\rho(r)=d+\rho^{-1}\log(2-e^{-\rho d})=\int_0^d\frac{2\,dt}{2-e^{-\rho t}}.
\]
The boundary $\rho=0$ gives $r^2$. Equation~(11) of \citet{blondel2021} fixes $s=1$, so $\rho=\epsilon^2$. The choice $s=\gamma$ gives $\rho=\beta$. In this appendix $D,S$ denote divided losses unless indicated otherwise. The Hessians of the divided losses in standardized coordinates equal the physical Hessians at the scaled signals. A derivative of order two along $\epsilon\zsc(m+tv)$ in physical loss units instead picks up a factor $\epsilon^2$.

For both rectangles below, all four ambient prediction Hessians at agreement at $x$ and $y$ exceed $0.01I$. The last six columns give strict lower bounds for the two negated cross scores and the signed quadratic forms of the midpoint Hessians on $v,w$. The first row covers every $0<\epsilon\le1/8$ for the fixed cost. The second also supplies margins for general costs at its square boundary.
\begin{center}
\begin{tabular}{@{}cccccccc@{}}
\toprule
$\rho$ & $g$ & $-D$ & $-S$ & $-D_{vv}$ & $-S_{vv}$ & $D_{ww}$ & $S_{ww}$\\
\midrule
$[0,1/64]$ & $[20/9,5/2]$ & $0.00001286$ & $0.0001335$ & $0.000562$ & $0.002358$ & $0.790$ & $0.821$\\
$[0,1/100]$ & $[50/23,8/3]$ & $0.00002951$ & $0.0001694$ & $0.000670$ & $0.002734$ & $0.788$ & $0.818$\\
\bottomrule
\end{tabular}
\end{center}
At $\epsilon=1/10$ and $g=\gamma_0$ the physical pair $(D,S)$, in units of $10^{-6}$, lies in
$(-1.67308,-1.67307)\times(-8.13098,-8.13097)$ for $s=1$ and
$(84.42748,84.42749)\times(150.29191,150.29192)$ for $s=\gamma$. The latter sharp sign is a pointwise result. At fixed $g=\gamma_0$, the ordinary score for $c_1$ is negative at $\epsilon=0.137$ and positive at $\epsilon=0.138$. The respective physical scores lie in $[-5.752,-5.751]\cdot10^{-8}$ and $[4.022,4.023]\cdot10^{-8}$. Continuity gives at least one zero between them. We selected the ranges after exploration.

\paragraph{Path sums and sign tests.}
Write $Z=\sum_P e^{-\beta H_P}$ and $M=\sum_P H_Pe^{-\beta H_P}$ for normalized path energies $H_P$. To propagate both, multiply the sum from the three predecessors by $e^{-\beta f}(1+\xi f)$ at each cell, where $\xi^2=0$ and $f=f_\rho(r)$. Start with unit mass just before the first cell. The final coefficients are $Z,M$. Two further commuting square-zero variables give first derivatives in each argument and the mixed derivative for any coordinate pair. For $u=e^{-\rho d}$ we use
\[
 f'=\frac{2r}{2-u},\qquad f''=\frac{2}{2-u}-\frac{2\rho r^2u}{(2-u)^2}.
\]
At agreement the prediction Hessian equals minus the mixed derivative of the uncentered objective, since both arguments move in the prediction self term. With subscripts denoting argument derivatives, these matrices have the form $N/T$ with
\[
\begin{aligned}
 N_D&=ZZ_{12}-Z_1Z_2^\top, & T_D&=\beta Z^2,\\
 N_S&=-M_{12}Z^2+(M_1Z_2^\top+Z_1M_2^\top+MZ_{12})Z-2MZ_1Z_2^\top, & T_S&=Z^3.
\end{aligned}
\]
We retain the full matrices at each endpoint and contract the numerators with $v,w$ at $m$. For the grids $xx,yy,xy$ indexed by $a,b,c$ respectively, $\log t\ge1-1/t$ gives the first bound below. The second is exact.
\[
 -D\ge\frac{Z_c^2-Z_aZ_b}{2\beta Z_c^2},\qquad
 -S=\frac{(M_aZ_b+M_bZ_a)Z_c-2M_cZ_aZ_b}{2Z_cZ_aZ_b}.
\]

\paragraph{Arithmetic at one node.}
There are $P_0=1{,}462{,}563$ paths of at most 19 cells. The checker encloses cell data on a $2^{-420}$ lattice using integer arithmetic, including integer square roots. For exponentials and logarithms it verifies exact conversion of each endpoint to decimal, expands the correctly rounded 114-digit value to both decimal neighbors and rounds back outwards. It stores each local coefficient within $2/Q$ of its enclosure, $Q=2^{256}$. Both exact and stored masses lie in $[0,1]$. All remaining coefficients have magnitude below $10^4$ by the derivative formulas for $|r|<2.6$, $\rho,\beta\le0.46$ and by direct checks on the stored values.

For a fixed derivative pair, each of the three markers can come from any of at most 19 factors. Every product coefficient is thus bounded by $B=(1+19\cdot10^4)^3$. Telescoping the cell replacements gives an error at most $8B(2/Q)$ per cell per path, with eight possible subsets of markers at the replaced factor. Each rounded dynamic programming update also injects less than $1/Q$ per coefficient, propagated with factor at most $8B$ along each suffix. There are at most $19P_0$ cell--suffix pairs, by attaching a fixed prefix at each cell. The final error per coefficient is at most $19P_0\cdot8B\cdot3/Q<10^{-50}$. The point checker enlarges each coefficient by this amount, encloses the logarithms directly and checks positive interval Schur pivots after subtracting $0.01I$ at both endpoints for the fixed cost.

\paragraph{From nodes to rectangles.}
Divide $Z,M$ and their derivatives by $P_0$ throughout the ratio formulas. Interpolate each numerator and denominator separately on $25\times33$ equidistant nodes in $[0,0.02]\times[0.375,0.46]$ for $(\rho,\beta)$. No interpoland divides by a complex partition sum. To bound the error, vary one coordinate at a time on the complex disks
\[
 |\rho-0.01|\le0.11,\qquad |\beta-0.4175|\le0.4,
\]
keeping the other in its real interval. On the first disk $|e^{-\rho t}|\le e^{0.338}<1.41$ for $0\le t\le d$. Hence the integrand of $f_\rho$ is analytic with positive real part. On the second disk $\Re\beta>0$ and $f_\rho\ge0$. Path weights have modulus at most one in either case. Using $|\rho|\le0.12$ gives $|f|<12$, $|f'|<9$ and $|f''|<11$. The corresponding path bounds are $228,171,209$. Differentiating the exponential then bounds first and mixed derivatives of the averaged mass by $171,30000$ and of the averaged moment by $40000,7\cdot10^6$. Substitution bounds every interpoland by $10^{10}$, including contractions since $\|v\|_1^2,\|w\|_1^2\le10$. At real nodes telescoping the products of degree at most three and flooring to units $2^{-160}$ gives error at most $1000(10^7)^2\,10^{-50}/P_0+2^{-160}<10^{-36}$ per interpoland.

On the grid $0,\ldots,k$, even after omitting node $i$, the $j$th nearest remaining node is within $j$ of any point in $[0,k]$. Hence the product of distances is at most $k!$, and dividing by $i!(k-i)!$ and summing over $i$ bounds the interpolation norm by $2^k$. If $i$ is a nearest node, restoring it adds a factor at most one, so the full nodal product on $[-1,1]$ is bounded by $k!(2/k)^{k+1}$. On a rescaled circle of radius $R>1$, each distance to a node and to the evaluation point is at least $R-1$. Cauchy's interpolation remainder is thus at most the function bound times
\[
 E(k,R)=\frac R{R-1}k!\left(\frac{2}{k(R-1)}\right)^{k+1}.
\]
Telescoping the two interpolation operators gives the total error bound, checked with rational arithmetic,
\[
 10^{10}\big[E(24,11)+2^{24}E(32,160/17)\big]+2^{56}10^{-36}<10^{-17}.
\]

\paragraph{Positivity between nodes.}
For each cardinal polynomial on $[0,1]$, write every factor $kX-j$ as $(k-j)X-j(1-X)$. Dividing the resulting coefficient of $X^r(1-X)^{k-r}$ by $\binom{k}{r}$ gives the Bernstein coefficient. The checker transforms both axes exactly and verifies the result at all nodes. After flooring coefficients in units of $10^{-17}$, three such units on each side cover flooring and the uniform error. Since Bernstein weights are nonnegative and sum to one, the minimum ratio of guarded lower numerator to guarded upper denominator bounds each positive ratio below. All lower denominators are positive. For every matrix coefficient $Q_0$ and denominator coefficient $t_0$ in these units the checker verifies
\[
 100Q_0-(t_0+3+3000)I\succ0
\]
by exact fraction-free elimination. The matrix allowance is $100\cdot10\cdot3$, since entrywise errors of three units have operator norm at most 30. Convexity yields the claimed $0.01I$ bound from $4\cdot25\cdot33=3300$ tests per rectangle.

\paragraph{An explicit tolerance for other fixed costs.}
For $c,A$ in Theorem~\ref{thm:fixed-cost}, let $\xi_c=\sup_{|r|\le3\epsilon}|c''(r)/(2A)-1|\le10^{-10}$ and now divide by $A\epsilon^2$. We bound changes from the square for ten-point signals of sup norm at most $1.5$, with $\beta\le1/2$. Interpolate linearly from $r^2$ to $c(\epsilon r)/(A\epsilon^2)$ with parameter $\theta$. A dot denotes its derivative. Two integrations give $|\dot f|\le\xi_c r^2$, $|\dot f'|\le2\xi_c|r|$ and $|\dot f''|\le2\xi_c$. Each path has $0\le H\le172$ and $|\dot H|\le172\xi_c$. The uncentered derivatives are $\E\dot H$ and $\E\dot H-\beta\Cov(H,\dot H)$. Bounding a covariance by one quarter of the product of the ranges, then centering, gives respective changes at most $344\xi_c$ and $15136\xi_c$.

For unit directions in the two arguments at agreement put $J=\beta H$, $U=\sqrt\beta H_1$, $V=\sqrt\beta H_2$, $W=H_{12}$. The Hessian bilinear forms are
\[
 K_D=-\E W+\Cov(U,V),\qquad
 K_S=-\E W+\Cov(W,J)+2\Cov(U,V)-\operatorname{Cum}(U,V,J).
\]
The second follows by differentiating $\beta K_D$ in $\beta$ at fixed cost. The cumulant is the expectation of the product of the three centered variables. Each row or column occurs at most ten times, and the path matrix has Frobenius norm at most $\sqrt{19}$. Cauchy--Schwarz gives $|U|,|V|\le2(1+\xi_c)\sqrt{10J/(1-\xi_c)}\le6.4\sqrt J$ and $|W|\le2(1+\xi_c)\sqrt{19}<9$. The dotted variables satisfy the same upper bounds times $\xi_c$, and $|\dot J|\le1.01\xi_c J$.

For increasing targets the consecutive gaps $\Delta_i$ satisfy $\sum_i\Delta_i^2\le9$. Taking either one-cell detour or the diagonal at each step and using convexity of $\log(1+2e^{-t})$ gives the unaveraged partition bound
\[
 Z\ge\prod_{i=1}^9(1+2e^{-\beta(1+\xi_c)\Delta_i^2})
 \ge(1+2e^{-\beta(1+\xi_c)})^9>1200 .
\]
Thus $\Pr(J\ge t)\le\min(1,e^{7.5-t})$ since $P_0<1200e^{7.5}$. Integration gives $\E J^3\le7.5^3+3(7.5)^2+6(7.5)+6<9^3$. Assign sizes $9,6.4\sqrt9,6.4\sqrt9,9$ to $J,U,V,W$. This moment bound controls the expected absolute product by the product of sizes through total power three in $J$. For $k$ factors of total power at most two, differentiating the Gibbs weights inserts $-(\dot J-\E\dot J)$. The derivative bound therefore gains a factor $(1.01k+2\cdot1.01\cdot9)\xi_c$, at most $20\xi_c,21\xi_c,22\xi_c$ for $k=1,2,3$. Expanding the covariance and third cumulant gives factors $21+2\cdot20=61$ and $22+3(21+20)+6\cdot20=265$ in units of $\xi_c$. Integrating over $\theta$ and taking the supremum over unit directions bounds the two Hessian changes by
\[
 (20\cdot9+61\cdot41\cdot9)\xi_c=22689\xi_c,\quad
 [20\cdot9+61(9^2+2\cdot41\cdot9)+265\cdot41\cdot9^2]\xi_c=930204\xi_c .
\]
These bounds preserve the endpoint and midpoint signs on $[20/9,5/2]$. They also apply to the two families in Appendix~\ref{app:network}, whose speeds at agreement are at most one. For example, on the quadratic family at step $h=-0.10$ the divided losses remain below $-5.96\cdot10^{-6}$ and $-19.48\cdot10^{-6}$, respectively. A risk bound over arbitrary standardized predictions additionally uses smoothness over the full residual range.

\section{Shared Directions and Risk Bounds from the Ten-Point Midpoint}\label{app:network}

\subsection{What survives averaging}

For $r\perp\{\mathbf1,m_n\}$, the map $r\mapsto x'=\zsc(m_n+r)$ has inverse $r=nx'/(m_n^\top x')-m_n$ on the standardized hemisphere $m_n^\top x'>0$. Thus a ball of positive radius in $r$ covers a neighborhood of relative dimension $n-2$. The radius in Theorem~\ref{thm:readout} can be chosen to preserve order. If $\|r\|\le a_0$ and $|h|\le h_0$, it suffices to have $\sqrt{2}(a_0+h_0)$ smaller than the smallest adjacent increment of $m_n$. This follows by taking the inner product of $r+hj$ with each difference of consecutive coordinate vectors, for $j=v,w$ extended by zeros as needed.

At an exact fit, $V\phi(u)=\mu(u)\mathbf1+s(u)(m_n+r(u))$ with $s(u)>0$. The row $m_n^\top V/n$ applied to the features returns $s(u)$ for every input. The change $hj m_n^\top V/n$ therefore produces the same raw step $h$ on every target and has norm at most $|h|\|V\|/\sqrt n$ in either spectral or Frobenius norm. This construction needs no lower bound on $s(u)$.

For a finite sample, more directions can survive averaging. Let $G_\phi=\E[\phi(u)\phi(u)^\top/s(u)^2]$ under its empirical law. For a change $hj d^\top$ the raw step at $u$ becomes $h d^\top\phi(u)/s(u)$. If the pointwise second derivatives at zero are at most $-k_v<0$ along $v$ and at least $k_w>0$ along $w$, the corresponding derivatives of either mean loss are at most $-k_v d^\top G_\phi d$ and at least $k_w d^\top G_\phi d$. Taking $d$ in the range of $G_\phi$ gives two common subspaces of dimension $\operatorname{rank}(G_\phi)$ with opposite strict signs. This rank is at least one plus the affine dimension of the observed $r(u)$ values, since centering $V\phi(u)/s(u)$ gives $m_n+r(u)$. The particular row above guarantees a strict change at \emph{every} input.

\subsection{Uniform bounds on two families}

We quantify the result along two curves through the same midpoint $m$ at $n=10$. Let
\[
 q=\frac{m^2-\mathbf1}{\|m^2-\mathbf1\|},\qquad
 r_a=m+a\ell,\qquad x_a=\zsc(r_a),\qquad y_j(h)=\zsc(r_a+hj),\qquad j\in\{v,w\},
\]
where the square is coordinatewise. With $\ell=v$, the targets $x_a$ trace the prediction curve in Figure~\ref{fig:loss}D (top). The choice $\ell=q$ gives a quadratic deformation with a larger range of shapes. Both vectors are unit and orthogonal to $\mathbf1,m$. Also $q^\top v=0$ by reversal symmetry.

For $20/9\le g\le5/2$ put $\beta=1/g$ and use the normalized cell cost
\[
 f_\rho(s)=\int_0^{s^2/2}\frac{2\,dt}{2-e^{-\rho t}} .
\]
At $\rho=0$ this is squared cost at temperature $g$. At $\rho=\epsilon^2>0$ this gives the scores for the fixed log-augmented cost $c_1$ on $(\epsilon x_a,\epsilon y_j(h))$ at $\gamma=\epsilon^2g$, divided by $\epsilon^2$ (Appendix~\ref{app:tencost}). Below, double primes denote derivatives in $h$ at zero. Every bound is a strict lower bound, simultaneous across each indicated shape and cost range and the full interval of $g$. The last two columns concern finite steps along $v$.
\begin{center}
\begin{tabular}{@{}llccccc@{}}
\toprule
$(\ell,\max |a|)$ & $\rho$ & $(-D_v'',-S_v'')$ & $(D_w'',S_w'')$ & $h$ & $10^6(-D,-S)$ & RMSE\\
\midrule
$(v,0.02)$ & $0$ & $(0.0024,0.007)$ & $(0.78,0.81)$ & $\pm0.08$ & $(2,9)$ & $0.0252$\\
$(q,0.2)$ & $0$ & $(0.0022,0.005)$ & $(0.78,0.81)$ & $+0.08$ & $(4,7)$ & $0.0252$\\
$(q,0.2)$ & $0$ & $(0.0022,0.005)$ & $(0.78,0.81)$ & $-0.08$ & $(5,15)$ & $0.0252$\\
$(q,0.2)$ & $0$ & $(0.0022,0.005)$ & $(0.78,0.81)$ & $-0.10$ & $(6,21)$ & $0.0315$\\
$(v,0.02)$ & $[0,0.01]$ & $(0.001,0.0034)$ & $(0.78,0.81)$ & $\pm0.05$ & $(0.15,1.2)$ & $0.0158$\\
$(q,0.2)$ & $[0,0.01]$ & $(0.00075,0.001)$ & $(0.78,0.81)$ & $-0.08$ & $(0.4,2.5)$ & $0.0252$\\
\bottomrule
\end{tabular}
\end{center}

The velocity $J=y_j'(0)=(j-x_a(x_a^\top j)/10)/\sqrt{1+a^2/10}$ has norm in $(0,1]$, since $m^\top r_a=10$ and $m^\top j=0$. Stationarity implies that curvature per unit output tangent is the tabulated derivative divided by $\|J\|^2$, preserving all lower bounds on magnitude. For $c_1$ the factors $\epsilon^2$ from physical loss and physical squared speed cancel.

Each raw increment is affine in $(a,h)$. At all four corners of each rectangle with $|h|\le0.10$ for $v$ or $|h|\le0.04$ for $w$, the increments exceed $0.03861$ on the arc and $0.01819$ on the quadratic family. Each raw coordinate has magnitude at most $1.5$ and the standard deviation is at least one. For $\ell=v$, the standardized squared RMSE is $2(1-\cos\theta)\ge\sin^2\theta$ for the angle between $r_a$ and $r_a+hv$, giving a lower bound $10h^2/[(10+0.02^2)(10+(0.02+|h|)^2)]$. For $\ell=q$, the squared RMSE is $2(1-\sqrt{(10+a^2)/(10+a^2+h^2)})\ge h^2/(10+a^2+h^2)$. These are errors of the displayed competitors.

\subsection{Certifying the signs on continuous parameter ranges}

\paragraph{Path moments.}
At a match let $U_1,U_2$ be the two first path derivatives along $J$ and $T$ the negative mixed derivative. A cell contributes $(f_\rho,f_\rho'J_i,-f_\rho'J_k,f_\rho''J_iJ_k)$ to $(H,U_1,U_2,T)$ at $s=x_{a,i}-x_{a,k}$. For $u=e^{-\rho s^2/2}$,
\[
 f_\rho'=\frac{2s}{2-u},\qquad f_\rho''=\frac2{2-u}-\frac{2\rho s^2u}{(2-u)^2}.
\]
The centered Hessian is minus the mixed derivative of the uncentered objective. Differentiating the Gibbs weights, then using $S=\partial_\beta(\beta D)$ at fixed $\rho$, gives
\[
 D_j''=\E T+\beta\Cov(U_1,U_2),\qquad
 S_j''=\E T+2\beta\Cov(U_1,U_2)-\beta\Cov(H,T)-\beta^2\operatorname{Cum}(H,U_1,U_2),
\]
where the third cumulant is the expectation of the product of the three centered variables.

Divide the partition sum $Z$ and weighted cost sum $M$ by the common path count $1{,}462{,}563$ throughout this calculation. The recursion accumulates weighted moments of $1,H,T,U_1,U_2,HT,U_1U_2,HU_1,HU_2,HU_1U_2$. Sum the three predecessor states, update products by adding the local increments, then multiply by the cell weight. A single artificial predecessor of the first cell carries unit mass, and division by the path count occurs at the end. For a curvature $\kappa$ with desired sign $\sigma$ and magnitude above $d$, test $(\sigma\kappa-d)Z^3>0$. Expansion cancels all denominators, so complex zeros of $Z$ do not obstruct interpolation.

For finite steps index the grids $(x_a,x_a),(y_v,y_v),(x_a,y_v)$ by $1,2,3$. Sufficient tests for $-D>d_D$ and $-S>d_S$ are
\[
 (1-2\beta d_D)Z_3^2-Z_1Z_2>0,\qquad
 (M_1Z_2+M_2Z_1)Z_3-2M_3Z_1Z_2-2d_SZ_1Z_2Z_3>0 .
\]
The first uses $\log t\ge1-1/t$ at $t=Z_3^2/(Z_1Z_2)$, and the second clears positive denominators.

\paragraph{Interpolation domains.}
For the full range of $\rho$, interpolate the sign tests at Chebyshev--Lobatto nodes of degree 24 along each of three axes. The shape variable is $a$ on the arc and $a^2$ on the quadratic family. Indeed simultaneous reversal and negation preserves costs and maps $m,v$ to themselves and $q,w$ to their negatives. Thus the tests for $\ell=q$ are even in $a$, including the finite changes along $v$. The other axes are $\beta\in[0.4,0.45]$ and $\rho\in[0,0.01]$. Separate degree-32 calculations at $\rho=0$ and, for the quadratic family, $\rho=0.01$ use $(a,\beta)$, splitting $a\ge0$ at $0.1$ on that family.

\paragraph{Analytic bounds.}
Map each real interval affinely from $[-1,1]$. Vary one coordinate at a time on and inside the Bernstein ellipse given by $(z+z^{-1})/2$, $|z|=R$, holding other coordinates real. The three ellipse parameters are $(16,16,30)$ for degree 24 and $(9,16)$ for degree 32. The following estimates bound the functions throughout these regions.

\begin{itemize}
\item On the shape ellipse $|a|\le0.425$. For the quadratic family at degree 24, $|a^2|\le0.02[1+(16+1/16)/2]=0.425^2$. Evenness and analyticity in $a$ on the disk give analyticity in $a^2$. At degree 32 use $0.15+0.05(9+1/9)/2<0.425$. The algebraic variance of $r_a+hv$ is $B=1+(a^2+h^2+2ah\ell^\top v)/10$, so $|B-1|<0.028$. Integrating the derivative of the principal inverse square root from 1 gives $|B^{-1/2}|<1.015$ and $|\Im B^{-1/2}|<0.015$. From $\|m\|_\infty<1.293$, $\|\ell\|_\infty<0.501$ and $\|v\|_\infty<0.437$, standardized entries have modulus below $1.6$ and imaginary part below $0.24$ in magnitude. At $h=0$, $|x_a^\top j|\le0.425(1.015)$ gives $\|J\|_\infty<0.62$.
\item For real $\rho$ and $|s|\le3.2$, $|u|\le e^{0.0512}<1.054$, hence $|f_\rho''|<2.4$. Taylor expansion from $\Re s$ gives $\Re f_\rho(s)\ge-1.2(\Im s)^2$. As $|\Im s|\le0.48$, path weights have modulus at most $\exp(0.45\cdot19\cdot1.2\cdot0.48^2)<20$.
\item On the $\beta$ ellipse $\Re\beta>0$ and $|\beta|<0.65$. On the $\rho$ ellipse $|\rho|<0.081$ and the real residual satisfies $|s|\le3$. Along the integration segment $|e^{-\rho t}|\le e^{0.3645}<1.45$, so the integrand has positive real part. In either case weights have modulus at most one.
\end{itemize}

The derivative and integral formulas give $|f_\rho|<18$, $|f_\rho'|<11$ and $|f_\rho''|<12$. At most 19 cells contribute to a path, giving $|H|\le342$, $|U_i|\le140$ and $|T|\le90$. If $W\ge1$ bounds the absolute weights, the expanded sharp curvature test is bounded by
\[
 W^3\big[90+2(0.65)(342\cdot90+2\cdot140^2)+6(0.65)^2\cdot342\cdot140^2+1\big]<10^9 W^3 .
\]
The other tests have smaller bounds. We use conservative bounds $10^{17},10^{12},10^{12}$ on the three respective ellipses and $10^{15}$ on each ellipse for the slices.

\paragraph{Error and positivity.}
For a function bounded by $M_0$ on the ellipse, its order-$k$ Chebyshev coefficient is bounded by $2M_0R^{-k}$ for $k>0$ by the Laurent expansion in $z$. Each mode above degree $d$ aliases to a mode bounded by one on the interval. Summing both tails bounds the interpolation error by $E(d,R,M_0)=4M_0 R^{-d}/(R-1)$. The discrete cosine formula bounds the operator norm by $2d+1$. Telescoping the interpolation operators gives the two error bounds
\[
\begin{aligned}
 E(24,16,10^{17})+49\big[E(24,16,10^{12})+49 E(24,30,10^{12})\big]&<3.368\cdot10^{-13},\\
 E(32,9,10^{15})+65 E(32,16,10^{15})&<1.457\cdot10^{-16}.
\end{aligned}
\]

The checker uses outward dyadic intervals in units of $2^{-168}$ with integer bounds on products, divisions and square roots. It converts each exponential or logarithm argument exactly to decimal, encloses the correctly rounded 58-digit result by its adjacent decimals and rounds outwards again. Half-angle identities from $\pi/2$ or $\pi/3$, the cosine recurrence and reflection enclose all nodes. At $\rho=0$ it evaluates the square directly.

After the discrete cosine transform with endpoint half weights, each axis is converted to Bernstein form on $[0,1]$ using
\[
 T_j(2t-1)=\sum_{i=0}^j(-1)^{j-i}\binom{2j}{2i}t^i(1-t)^{j-i}.
\]
This follows by expanding the real part of $(\sqrt t+\mathrm i\sqrt{1-t})^{2j}$. Multiply by $(t+(1-t))^{d-j}$ and divide the coefficient of $t^k(1-t)^{d-k}$ by $\binom dk$. Since tensor Bernstein weights are nonnegative and sum to one, the smallest lower coefficient bound minus the analytic error bounds the sign test from below. The minima after subtraction exceed $1.90\cdot10^{-9}$ over 14 three-variable tests and $3.81\cdot10^{-9}$ over 40 slice tests.

\subsection{An explicit constant for Corollary~\ref{cor:risk}}\label{app:risk-constant}

Let $B$ denote either uncentered objective in normalized units. On the centered ball of radius $\sqrt n$ assume the cell cost satisfies $0\le f''\le L$ over all residuals and $f(0)=f'(0)=0$. Set $s_0=Ln^2/\min I_n$ where $I_n$ is the normalized temperature interval. Then
\[
 \|\partial_{12}B\|_{\mathrm{op}}\le K=Ln(1+9s_0+8s_0^2).
\]
To see this, take arbitrary unit directions in the two inputs and again write $U_1,U_2,T$ for the two path derivatives and negative mixed derivative. Each coordinate occurs at most $n$ times on a path. The repeated residual vector therefore has norm at most $2n$, and each repeated direction has norm at most $\sqrt n$. Consequently $0\le H\le A_0=2Ln^2$, $|U_i|\le B_0=2Ln^{3/2}$ and $|T|\le C_0=Ln$. The same mixed derivative formulas as above hold at unequal inputs. Cauchy--Schwarz bounds $|\Cov(U_1,U_2)|$ by $B_0^2$, $|\Cov(H,T)|$ by $A_0 C_0/2$ and the absolute third cumulant by $A_0B_0^2$ since $|H-\E H|\le A_0$. Thus both mixed derivatives have magnitude at most $C_0+2\beta B_0^2+\beta A_0 C_0/2+\beta^2 A_0B_0^2\le K$. The same bound holds for a convex mixture.

For $d=y-x$, symmetry and two integrations give
\[
 (\ctr B)(x,y)=-\tfrac12\int_0^1\int_0^1\partial_{12}B(x+sd,x+td)[d,d]\,ds\,dt.
\]
Hence $|(\ctr B)(x,y)|\le K\|d\|^2/2$. If a competitor in $\mathcal F$ guarantees risk at most $-\delta$, then $R_*\le-\delta$ and $\E\|f-x\|^2/n\ge2[\delta-(R(f)-R_*)]_+/(nK)$. For the ten-point quadratic family under squared cost take $L=2$, $s_0=90$, $K=1{,}312{,}220$ and $\delta=(6\alpha+21(1-\alpha))10^{-6}$ at $h=-0.10$. When $\mathcal F$ contains this update, every sequence in $\mathcal F$ approaching optimal risk satisfies $\liminf_k\sqrt{\E\|f_k(u)-x(u)\|^2/10}\ge9.5\cdot10^{-7}$. The larger $0.0315$ bound applies to the explicit competitor. For the fixed costs of Theorem~\ref{thm:fixed-cost}, uniform convergence of the normalized second derivatives allows $L=3$ for sufficiently small $\epsilon$. Multiply the normalized risk gap by $A\epsilon^2$ and the squared reconstruction error by $\epsilon^2$ to restore physical units.

\section{Fixed Amplitude at Low Temperature}\label{app:low}

\paragraph{Claim.}
Fix $n>10$ and a physical standard deviation $b>0$. In addition to the hypotheses of Theorem~\ref{thm:fixed-cost}, suppose $c$ is $C^2$ near $[-2b\sqrt n,2b\sqrt n]$ and strictly positive away from zero there. This holds for $c_1$ with $b=1$, and for any cost in that theorem if we choose $b$ sufficiently small once. At each sufficiently low temperature we can choose increasing targets of standard deviation $b$ with the endpoint and midpoint properties in Theorem~\ref{thm:saddle}. The shared readout conclusion holds on a neighborhood of the midpoint. For any law there, take a class as in Corollary~\ref{cor:risk} with outputs rescaled by $b$. Assume it admits the step $(\tau/s)\Delta_v$ defined below for one fixed sufficiently small $\tau\ne0$ at all sufficiently low temperatures. In physical units
\[
 R_*=-\Theta(\gamma),\qquad
 R(f)-R_*=o(\gamma)\ \Longrightarrow\
 \E\|f(u)-x(u)\|^2/n=\Theta(\gamma).
\]
Here both the targets and the neighborhood vary with $\gamma$. The implied constants may depend on the fixed length, amplitude and cost.

\paragraph{Keeping the variance fixed.}
Let $k=n-10$, $r=(0^{10},1,\ldots,k)$ with ten leading zeros, and $C_n=\operatorname{Var}(r)>0$. Append $T=(\padgap,2\padgap,\dots,k\padgap)$ to the ten-point $x,y,p$ of Appendix~\ref{app:ten}. The endpoints before standardization have common mean $\mu=\padgap\bar r$ and variance
\[
 s^2=10/n+C_n\padgap^2.
\]
Choose $\padgap>0$ so $s^2=Ab^2\gamma_0/\gamma$ and put $\lambda=Ab^2/s^2=\gamma/\gamma_0$. Thus the gaps inside the ten-point prefix are of order $\sqrt\gamma$ in physical units. The gaps separating successive tail levels tend to $b/\sqrt{C_n}$.

Write $P(a)=(a,T)-\mu\mathbf1$ and $\Phi(a,u)=b(P(a)+u)/s$ for $a\in\{x,y,p\}$ and bounded $u=(u_0,u_1)\in\RR^{10}\times\RR^k$. For either centered loss $\mathcal L$, the following convergence holds uniformly with two derivatives in the perturbations on any fixed bounded box:
\[
 \lambda^{-1}\mathcal L^c_\gamma\big(\Phi(a,u),\Phi(a',u')\big)
 \ \longrightarrow\
 \mathcal L^{\rm sq}_{\gamma_0}(a+u_0,a'+u'_0)+\|u_1-u'_1\|^2 .
\]
Indeed, dividing costs and temperature by $\lambda$ sends the temperature to $\gamma_0$. A bounded raw residual $d$ has $c(bd/s)/\lambda\to d^2$ through two derivatives. An incorrect tail correspondence has raw residual $j\padgap+O(1)$ for some nonzero integer $j$. Its physical limit $bj/\sqrt{C_n}$ is nonzero. The divided cost grows at least as a positive constant times $s^2$, with derivatives of orders one and two bounded by $O(s)$ and $O(1)$. Such paths vanish in both weighted sums through two derivatives. The surviving paths consist of a complete prefix alignment followed by the diagonal suffix. The latter adds the same cost to every prefix alignment and zero to each self grid. A diagonal path bounds the divided partition sums away from zero.

Consequently the cross scores have the signs of the original ten-point scores. The physical endpoint Hessians converge to $A$ times the corresponding ten-point Hessians direct-summed with $2I_k$, since $\lambda(s/b)^2=A$. At the standardized midpoint $m_n=\zsc((p,T))$, the identity $s_p^2=s^2-\|x-y\|^2/(4n)$ gives $s m_n=P(p)+O(s^{-1})$. Thus it is the arithmetic midpoint $p$ whose strict signs are needed.

\paragraph{A common readout step.}
Take $Q\perp\{\mathbf1,m_n\}$ with $\|Q\|\le a$ and define $Z(Q)=b\zsc(m_n+Q/s)$. For $j=v,w$ extended by zeros,
\[
 (s/b)Z(Q+\tau j)=
 \frac{s m_n+Q+\tau j}{\sqrt{1+\|Q+\tau j\|^2/(ns^2)}}=
 P(p)+Q+\tau j+O(s^{-1}).
\]
The approximation holds through two $\tau$ derivatives. Apply the preceding limit to $(Z(Q),Z(Q+\tau j))$. The suffix term vanishes. At $p$ the two descending curvatures are below $-0.003$ and the ascending ones exceed $0.75$ (Table~\ref{tab:ten}). By continuity these bounds hold for the divided second derivatives when $a,|\tau|$ are sufficiently small and $s$ sufficiently large. Require also that $\sqrt2(a+|\tau|)$ be smaller than the least gap in $p$ to preserve order. Integrating twice gives a score at most $-0.0015\lambda\tau^2$ along $v$ and at least $0.375\lambda\tau^2$ along $w$. The change $(\tau/s)\Delta_j$ in Theorem~\ref{thm:readout} effects exactly this step. The physical neighborhood radius and the displacement for fixed nonzero $\tau$ are of order $\sqrt\gamma$.

\paragraph{Risk and reconstruction rates.}
Let $X'=Z(Q)$, let $Y'$ be a prediction with zero mean and norm $b\sqrt n$, and let $H_{\min}$ be their least path cost among $N$ paths. The soft minimum is between $H_{\min}-\gamma\log N$ and $H_{\min}$. Adding $\gamma$ times the path entropy gives the sharp objective, between $H_{\min}$ and $H_{\min}+\gamma\log N$. The least self cost is zero. Therefore either centered loss and every fixed convex mixture obey
\[
 H_{\min}-\gamma\log N\le\mathcal L(X',Y')\le H_{\min}+\gamma\log N.
\]
The competitor above gives $-\gamma\log N\le R_*\le-c_0\gamma$ with $c_0=0.0015\tau^2/\gamma_0>0$. For $\|Y'-X'\|\le b/s$ the uniform derivative limit gives a bounded physical Hessian along the chord, independently of $s$. For larger errors use $\gamma=Ab^2\gamma_0/s^2$ and the entropy bound. Together with stationarity these imply $\mathcal L(X',Y')\ge-K_0\|Y'-X'\|^2$ for a fixed $K_0$. This proves the lower error rate whenever the excess risk is $o(\gamma)$.

For the upper rate let $X_\infty=b\zsc(r)$. Then $\|X'-X_\infty\|=O(\sqrt\gamma)$ uniformly. The limiting levels are separated by $d=b/\sqrt{C_n}$. On a minimizing path let $D_P$ be the largest absolute difference between a matched entry of $X_\infty$ and one of $Y'$. We claim $\|Y'-X_\infty\|^2\le\max(n,4n^3 C_n)D_P^2$. For $D_P\ge d/n$ use $\|Y'-X_\infty\|\le2b\sqrt n$. Otherwise every column matches only one level. The ordered list of column levels includes every level and its sum differs from $\sum_j Y'_j=0$ by less than $d$. Since its sum differs from that of $X_\infty$ by an integer multiple of $d$, they agree. The latter sum is minimal among lists covering every level, with all nine extra entries at the lowest level. Thus the list equals $X_\infty$ and each coordinate error is at most $D_P$.

By compactness $c(t)\ge c_-t^2$ for some $c_->0$ on the residual range. Hence $D_P\le\|X'-X_\infty\|_\infty+\sqrt{H_{\min}/c_-}$. The entropy inequality gives $\E H_{\min}=O(\gamma)$ at excess $o(\gamma)$, proving the upper rate. The exact fit itself has excess of order $\gamma$, so excess merely tending to zero would not suffice.

\paragraph{An eleven-point example.}
For $n=11$, $b=1$, $c=c_1$ and $\padgap=35$, the variance condition gives $\gamma\in[0.02287919,0.02287920]$. Interval arithmetic places the endpoint cross scores below $-1.676\times10^{-6}$ for $D$ and $-8.052\times10^{-6}$ for $S$, and certifies common descent along $v$ and common ascent along $w$ at the midpoint. This certificate does not establish positive definiteness of the endpoint Hessians at this spacing.

\section{Length and Temperature Limits}\label{app:regimes}
We derive the curvature limit corresponding to \citet[Prop.~5]{blondel2021} and compute its smallest eigenvalue.

\begin{proposition}[Limits for a fixed target]\label{prop:limits}
For a fixed target of length $n\ge2$, the ambient prediction Hessians of $D$ and $S$ at a match both converge to $2\Pi$ as $\gamma\to\infty$, where $\Pi$ is the matrix of cell visit probabilities under a uniform alignment. With $N=n-1$ and the central Delannoy number $\mathrm{Del}(N,N)$, $\lambda_{\min}(\Pi)=2^N/\mathrm{Del}(N,N)>0$. If consecutive target values differ, both Hessians converge to $2I$ as $\gamma\downarrow0$.
\end{proposition}

For a fixed target with distinct neighbors, any negative curvature at agreement is thus confined to intermediate temperatures. In the length extension of Theorem~\ref{thm:saddle} for $n>10$, the standardized prefix gaps shrink with $\gamma$. At the other extreme, the limit can be poorly conditioned. The smallest eigenvalue of $2\Pi$ is about $\TwoPiMin$ at $n=128$.

\paragraph{Temperature transfer.}
Put $\beta=1/\gamma$ and $f(\beta)=\beta D_{1/\beta}$. Centering $-\partial_\beta\log Z=M/Z$ gives $f'(\beta)=S_{1/\beta}$.

\begin{proposition}\label{prop:sign-transfer}
For a fixed equal-length pair, if the ordinary loss is negative at some positive temperature, then the same pair has both losses negative at some common positive temperature.
\end{proposition}
\begin{proof}
As $\beta\to0$, the three partition sums tend to the same path count because their grid shapes agree. Thus $f$ extends continuously to $f(0)=0$. Suppose $f(\beta_1)<0$ and let $\beta_0$ be the last zero on $[0,\beta_1]$. The mean value theorem gives $\beta_*\in(\beta_0,\beta_1)$ with $f'(\beta_*)=f(\beta_1)/(\beta_1-\beta_0)<0$. Since $f(\beta_*)<0$, both losses are negative at $\gamma=1/\beta_*$.
\end{proof}

\begin{proposition}[Temperature transfer of curvature]\label{prop:transfer}
Fix a smooth temperature-independent, equal-length prediction curve $q$ through $x$, and let $\kappa_D(\gamma),\kappa_S(\gamma)$ be the second derivatives of $D_\gamma(x,q(t))$ and $S_\gamma(x,q(t))$ at $t=0$. If $\kappa_D(\gamma_0)<0$, there is a $\gamma>\gamma_0$ for which both $\kappa_D(\gamma)$ and $\kappa_S(\gamma)$ are negative on that curve.
\end{proposition}
\begin{proof}
Put $h(\beta)=\partial_t^2[\beta D_{1/\beta}(x,q(t))]_{t=0}$. Finite partition sums are positive at $\beta=0$, so their log derivatives commute with the two curve derivatives there and at positive $\beta$. Equal grid shapes give $\beta D=0$ at $\beta=0$ along the entire curve, whence $h(0)=0$ and $h'(\beta)=\kappa_S(1/\beta)$. Apply the last-zero argument above to $h$ on $[0,1/\gamma_0]$. The interior point gives both signs at a strictly higher temperature.
\end{proof}

\paragraph{A four-point sharp example.}
Take $a=(0,48,48,48)$ and $b=(1,-1,1,48)$ in their original units and set $q=e^{-1/\gamma}=127/128$. Each $4\times4$ grid has 63 paths. Grouping them by integer cost $k$ with counts $n_k$ gives the mean cost $\sum_k k n_k q^k/\sum_k n_k q^k$ as an exact rational. Centering the three means gives $S_\gamma(a,b)\simeq-0.05125170$.

\paragraph{Padding grid for the four-point example.}
For the four-point construction above we evaluated $x=(0,B,B,B)$ and $y=(1,-1,1,B)$ on the fixed grid $B\in\{8,16,32,48\}$, $q=e^{-1/\gamma}\in\{31/32,127/128,255/256\}$. Only $B=48$, $q=127/128$ gave negative sharp loss. At $B=48$ the neighboring temperatures gave positive sharp loss. A planned check that required negative sharp loss at two temperatures of this grid was therefore not met. Continuity gives an open set of fixed-length counterexamples around the reported pair.

\subsection{Fixed-target limits (Proposition~\ref{prop:limits})}
\begin{proof}
The high-temperature expansion of each finite log partition in $\beta=1/\gamma$ has a constant path-count term and a linear term given by the uniform mean cost. The corresponding centered Hessian of the mean cost is $2\Pi$ by mixed differentiation. For the sharp objective the same conclusion follows by differentiating the expansion of $\beta D$. All expansions and their input derivatives are analytic near $\beta=0$.

A path through $(i,j)$ splits into independent prefix and suffix choices. In zero-based indices this gives $\mathrm{Del}(N,N)\Pi_{ij}=\mathrm{Del}(i,j)\mathrm{Del}(N-i,N-j)$. Expanding the path generating function $1/(1-s-t-st)$ around $(1-s)(1-t)-2st$ gives $\mathrm{Del}(i,j)=\sum_a 2^a\binom{i}{a}\binom{j}{a}$. Thus $\mathrm{Del}(N,N)\Pi$ is the sum of outer products $2^{a+b}p_{ab}p_{ab}^{\top}$, with $p_{ab}(i)=\binom{i}{a}\binom{N-i}{b}$. Terms with $a+b>N$ vanish and those with $a+b=N$ sum to $2^N I$. The vector $((-1)^i\binom{N}{i})_{i=0}^N$ kills every remaining vector by the $N$th finite-difference identity for polynomials of degree below $N$. This attains the bound.

At a match, every path leaving the diagonal incurs at least $\Delta_{\min}^2$, where $\Delta_{\min}=\min_i|x_{i+1}-x_i|>0$. Near the match, continuity and finiteness preserve a gap of at least $\Delta_{\min}^2/2$ above the diagonal path. Factor its weight out of the partition sum. In either objective the remainder and its first two input derivatives are bounded by a polynomial in $\beta$ times $\exp(-\beta\Delta_{\min}^2/2)$ as $\beta\to\infty$. The diagonal cost alone gives the squared Euclidean reconstruction loss and Hessian $2I$.
\end{proof}

\section{Common Directions and Curvature Moments}\label{app:map}
\paragraph{Proof of Proposition~\ref{prop:test}.}
For unit $v$ write $a(v)=v^\top Av$ and $b(v)=v^\top Bv$. We show
\[
 \eta(A,B)=\min_{\|v\|=1}\max\{a(v),b(v)\}.
\]
Write $\eta=\eta(A,B)$. For every $u$ and unit $v$, the lowest eigenvalue of the mixture is at most $u a(v)+(1-u)b(v)\leq\max\{a(v),b(v)\}$. This gives the $\leq$ direction. At a maximizing $u$, write $E$ for the lowest eigenspace and $J=A-B$. The right and left slopes of the concave lowest eigenvalue are respectively the minimum and maximum of $v^\top Jv$ over unit $v\in E$. Indeed, comparing the variational minimum with an active vector bounds each slope from one side. Compactness gives the reverse bound by taking limits of minimizing vectors at neighboring parameters. At an interior maximum these slopes bracket zero, so a unit vector in $E$ has $v^\top Jv=0$. Its two curvatures equal $\eta(A,B)$. At $u=0$ the right slope is nonpositive. A minimizing vector in $E$ has $v^\top Av\leq v^\top Bv=\eta$. At $u=1$ use the nonnegative left slope. With $A=H_D$, $B=H_S$ this decides common descent. Applying the identity to $-H_D,-H_S$ decides common ascent.\qed

\paragraph{Curvature from path moments.}
Put $\beta=1/\gamma$. For a unit tangent $v$ set $U=\partial_1H_P[v]$, $V=\partial_2H_P[v]$ and $T=\sum_{(i,j)\in P}v_iv_j$ at a match. The mixed derivative of each path energy is $-2T$. Differentiating the normalized weights in the free-energy gradient and using the negative mixed derivative identity from Section~2 gives $\kappa_D=2\E T+\beta\Cov(U,V)$. Set $H=H_P$ and evaluate all expectations at self-alignment. Let $C_3=\E[(U-\E U)(V-\E V)(H-\E H)]$. Differentiating $\kappa_D=2\E T+\beta\Cov(U,V)$ with respect to $\beta$ gives
\begin{align*}
 \kappa_S={}&2\E T+2\beta\Cov(U,V)\\
             &-2\beta\Cov(T,H)-\beta^2 C_3 .
\end{align*}
This follows from $\kappa_S=\partial_\beta(\beta\kappa_D)$ and $\partial_\beta\E T=-\Cov(T,H)$.

\paragraph{Computing both tangent Hessians.}
Write $p_{ij}$ for the probability that a path visits cell $(i,j)$ and $m_{ij}=\E[H\,\mathbf{1}_{(i,j)\in P}]$. Prefix path sums including the cell and suffix sums excluding it yield both quantities. Differentiating with respect to $b_j$ gives the gradients of $F,G$ by summing $2(b_j-a_i)$ times $p_{ij}$ and $p_{ij}-\beta(m_{ij}-\E[H]p_{ij})$, respectively. For an orthonormal tangent basis $Q$, differentiating in the first input along each column and projecting in the second gives $-Q^\top\partial_{21} B\,Q$ for each uncentered $B$. We use binary64 complex steps of $10^{-20}$, verify symmetry before diagonalization, and compare the fixed-witness Rayleigh quotients against separately computed Gibbs products and interval certificates. For the scalar pencil, trial eigenvalues lower-bound the minimum achievable worst curvature, while explicit unit directions upper-bound it. A near-multiple eigenvalue can require mixing the two lowest vectors. We retain both bounds and label unresolved signs when they straddle the tolerance. Numeric spectra and the direction classifications outside the interval tables are floating-point diagnostics. Appendix~\ref{app:map-comparison} compares two ways to choose directions at each target and temperature.

\newcommand{\RecordedCounts}{%
Allen V1 firing rate & 6/64 & 30/64 & 58/64 \\
HAR acceleration & 1/54 & 25/54 & 48/54 \\
PTB-XL lead II & 2/54 & 18/54 & 41/54 \\
PS1 pressure & 40/54 & 54/54 & 54/54 \\
}

\newcommand{\RecordedIntervals}{%
V1 unit 950935615 & Descent & $[-0.05313, -0.05312]$ & $[-0.06192, -0.06191]$ \\
 & Ascent & $[2.80240, 2.80241]$ & $[2.81959, 2.81960]$ \\
\addlinespace[2pt]
HAR test row 80 & Descent & $[-0.08263, -0.08262]$ & $[-0.11947, -0.11946]$ \\
 & Ascent & $[2.51735, 2.51736]$ & $[2.34408, 2.34409]$ \\
\addlinespace[2pt]
PTB-XL record 04979 & Descent & $[-0.02880, -0.02879]$ & $[-0.10068, -0.10067]$ \\
 & Ascent & $[2.76414, 2.76415]$ & $[2.80942, 2.80943]$ \\
\addlinespace[2pt]
PS1 cycle 6 & Descent & $[-0.00553, -0.00552]$ & $[-0.02040, -0.02039]$ \\
 & Ascent & $[2.82375, 2.82376]$ & $[2.82313, 2.82314]$ \\
}

\section{Shared Saddles on Measured Signals}\label{app:field}
We tested whether an exact prediction can be a shared saddle when the target comes from a recording. Each target spans 1.92 seconds in 24 bins of 80\,ms. We centered each curve and divided it by its own population standard deviation. At each temperature we held the target fixed and considered changes to the standardized prediction.

\begin{table}[H]
\centering
\caption{At $\gamma=8$, more than half the targets in each sample met the shared saddle criterion. At $\gamma=0.25$, only PS1 pressure crossed that mark. Entries count detections on the same targets at each full-square temperature.}\label{tab:field}
\begin{tabular}{lrrr}\toprule
Signal & $\gamma=0.25$ & $\gamma=2$ & $\gamma=8$\\\midrule
\RecordedCounts
\bottomrule\end{tabular}
\end{table}

\paragraph{Record selection.}
For Allen Neuropixels V1 \citep{allen2019,siegle2021}, a fixed hash selected two quality-filtered units per mouse in 32 sessions from distinct mice. We averaged spike counts over each unit's 9 or 10 valid odd repeats of the opening of \texttt{natural\_movie\_one} and divided by bin duration.

UCI HAR \citep{anguita2013,uci} supplied the first test window for each of six activities in each of nine participants. We averaged four consecutive readings of total acceleration on the phone's $x$ axis per bin.

For PTB-XL v1.0.3 \citep{ptbxl,ptbxlrelease,physionet}, we kept the lowest record ID per patient in fold 10 and selected 54 patients by a fixed hash. For UCI hydraulic pressure \citep{helwig2015}, we split 2,205 cycles from the single rig described by \citet{helwig2015system} into 54 consecutive blocks and selected one cycle per block by hash. We used the first 192 samples of lead II or PS1 at 100\,Hz, averaging eight readings per bin. The counts describe these samples. Units share mice, activities share participants, and cycles share a rig.

\paragraph{Numerical detection.}
We applied Proposition~\ref{prop:test} in the full tangent space. A detection requires one unit direction with both curvatures below $-10^{-6}$ and another with both above $10^{-6}$. Numerical upper and lower bounds resolved all 678 target--temperature decisions at that margin in double precision. At $\gamma=8$, a majority of targets met the criterion in every group. At $\gamma=0.25$ only PS1 passed this mark.

\begin{table}[H]
\centering
\caption{Interval arithmetic certifies a shared saddle on one selected target per source at $\gamma=2$. Each row bounds both losses' curvatures along the same unit tangent. Intervals round outwards to five decimals.}\label{tab:field-cert}
\begin{tabular}{llcc}\toprule
Record & Direction & Ordinary $D$ & Sharp $S$\\\midrule
\RecordedIntervals
\bottomrule\end{tabular}
\end{table}

\paragraph{Checking individual records.}
We took the first eligible record under each study's ordering at $\gamma=2$. HAR also required a simultaneous negative finite step and ECG used the two extreme ordinary directions. We projected the saved integer directions onto the exact tangent space and normalized them. We applied the interval derivative recurrence in Appendix~\ref{app:ten} to each tangent, varying both arguments of the prediction self term. The four checks establish existence on the selected records.

\section{Reconstructing UCR Signals Near Agreement}\label{app:ucr}
\paragraph{Design and scope.}
We reused the 32 length-128 targets from Figure~\ref{fig:map}, checking the SHA-256 digest of each standardized vector. The four collections and row order were fixed for the panel. We selected the fitting condition after seeing the curvature counts. All examples use training rows without class labels. The minimum values over the $4\binom{8}{2}=112$ unordered within-collection pairs were $0.374$ for $D$ and $0.331$ for $S$. 

\begin{figure}[!ht]
\centering\includegraphics[width=.82\linewidth]{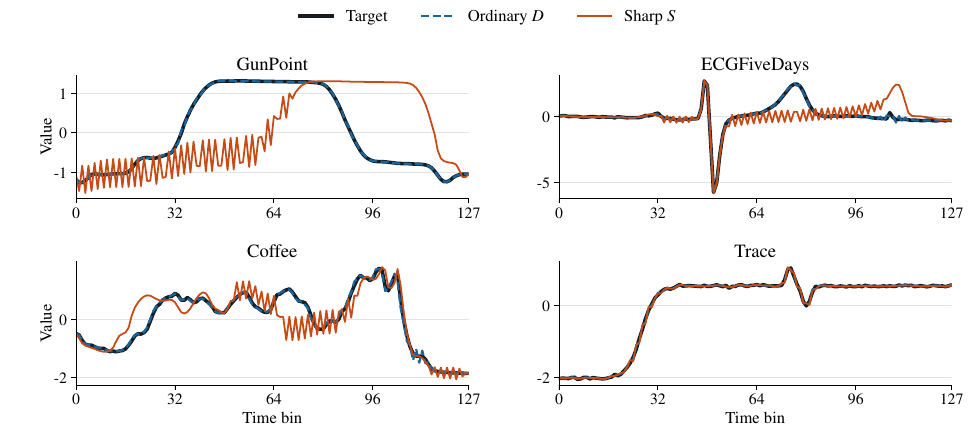}
\caption{The sharp fit shifts a falling edge in GunPoint and a late peak in ECGFiveDays, while both fits stay close to the Trace target. Each panel shows the first record under the sampling rule for its collection. For each squared-cost loss we show the BFGS fit with median RMSE over five starts.}
\label{fig:ucr_examples}
\end{figure}

\paragraph{Optimization.}
For target $i=0,\ldots,31$ and start $k=0,\ldots,4$ we used NumPy seed $[677110,i,k]$ to draw a Gaussian tangent and rescaled the chord to RMSE $0.005$. We optimized $L(x,\zsc(b))$ over $b\in\mathbb R^{128}$, differentiating both appearances of the output in its self-term and projecting through $\zsc$. For the matched cost the local weight is $u/(2-u)$ with $u=\exp(-r^2)$ at $\gamma=1$. The same five starts enter every condition. The endpoint checks require projected gradient infinity norm at most $10^{-6}$ at the standardized output and loss no larger than the initial value plus $10^{-10}$.

\begin{table}[H]
\centering
\caption{For sharp $S$, median final RMSE was similar under BFGS ($0.488$) and L-BFGS-B ($0.483$). We take medians over five starts, then over 32 targets. Counts require at least three of five starts to reach or exceed the RMSE cutoff, regardless of loss sign. Iteration columns use $0.02$, count across restarts and carry the last output forward after termination.}
\label{tab:ucr}
\begin{tabular}{llrrrrrrrrr}\toprule
&&&\multicolumn{4}{c}{Final RMSE cutoff}&\multicolumn{4}{c}{Iteration}\\
\cmidrule(lr){4-7}\cmidrule(lr){8-11}
Solver & Loss & Median & 0.01 & 0.02 & 0.05 & 0.10 & 10 & 25 & 50 & 100\\\midrule
\UcrRows
\bottomrule\end{tabular}
\end{table}

\paragraph{Solver status and numerical checks.}
BFGS used a gradient tolerance of $10^{-9}$ and at most 500 iterations per call. Of 480 final statuses, 439 reported precision loss and 41 hit the iteration limit. In an initial L-BFGS-B comparison with function and gradient tolerances $10^{-12}$ and $10^{-7}$, only 308/480 endpoints passed our checks. We retained those logs and repeated with $10^{-15}$ and $10^{-8}$ (2,000 iterations, 60 line-search steps). Both reported solvers allowed one restart from the standardized endpoint if its projected gradient exceeded $10^{-6}$. The pilot allowed none. All 480 tight L-BFGS-B fits passed the checks and 457 returned solver success. An independent antidiagonal path sum in extended precision re-evaluated all 1,440 final losses with maximum absolute discrepancy below $5.4\times10^{-14}$.

\subsection{Target-specific penalties}\label{app:penalties}
The penalty experiment follows the unpenalized fits. It tests whether the sign change predicted by Corollary~\ref{cor:threshold} is accompanied by a change in the attained reconstruction errors. We reuse the same targets, starts, projected gradients and BFGS settings. The weight and penalty depend only on the standardized target, never on a fitted endpoint.

\begin{figure}[!ht]
\centering\includegraphics[width=.95\linewidth]{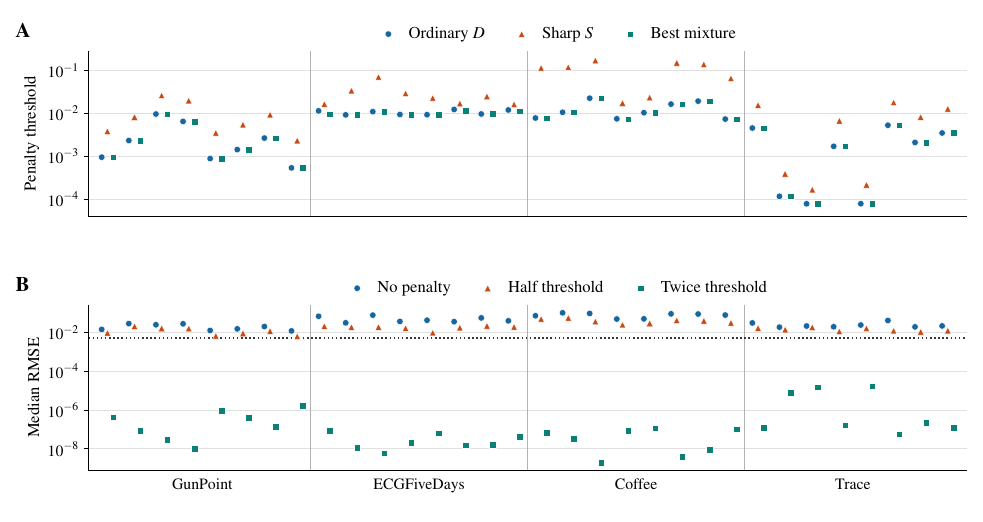}
\caption{On all 32 UCR targets, median final RMSE exceeded the initial $0.005$ at half the estimated penalty threshold and fell below it at twice the threshold. \textbf{A} On 28 targets the threshold for removing negative curvature was the same for $D$ and the mixture maximizing minimum tangent curvature. \textbf{B} Points show five-start medians for this mixture. The dotted line marks the starting error. Both panels use the target order of Figure~\ref{fig:ucr} and logarithmic vertical axes.}
\label{fig:penalty}
\end{figure}

\paragraph{Bounding the optimal weight's performance.}
For each target, let $h(u)$ be the minimum eigenvalue of $uH_D+(1-u)H_S$. We evaluated $u=0,1$, then bisected $[0,1]$ using the slope $v^\top(H_D-H_S)v$ for a unit minimizing eigenvector $v$. This is a supergradient of the concave function $h$. A positive slope rules out the interval strictly to the left and a negative one rules out the interval strictly to the right. Each evaluation gives bounds
\[
  h(u)\ \leq\ \eta(H_D,H_S)\ \leq\ \max(v^\top H_Dv,v^\top H_Sv).
\]
We kept the largest lower bound and the smallest upper bound. For an eigenvalue gap below $10^{-7}$, we also tested an equal-curvature combination of the lowest two vectors when the projected difference had eigenvalues of opposite signs. The final numerical bounds differed by less than $8\times10^{-12}$ on every target. The best tested weight and minus half its $h$ value supplied the fixed mixture and threshold. These are floating-point estimates. For the individual losses we used their separate minimum eigenvalues.

The maximizing mixture assigned weight one to $D$ on 28 targets and $0.70$--$0.96$ on the other four. All 32 maxima were negative. The median $\rho$ was $0.00730$ for the mixture, $0.00737$ for $D$ alone and $0.0172$ for $S$ alone. At half the mixture threshold, 58 of 160 starts ended at RMSE at least $0.02$.

\begin{table}[H]
\centering
\caption{At half the estimated threshold $\rho$, all 160 fits scored below $-10^{-10}$ after adding $\lambda\|y-x\|^2$. At twice $\rho$, none did. For each target we choose the mixture maximizing minimum tangent curvature and take the median RMSE over five starts. The last two columns report the median across targets and the count at or above $0.02$.}\label{tab:penalty}
\begin{tabular}{lrrr}\toprule
$\lambda$ & Negative fits & Median RMSE & Targets\\\midrule
$0$ & 160/160 & $0.0333$ & 25/32\\
$\rho/2$ & 160/160 & $0.0172$ & 11/32\\
$2\rho$ & 0/160 & $8.7\times10^{-8}$ & 0/32\\\bottomrule
\end{tabular}
\end{table}

\paragraph{Checks on all five conditions.}
In addition to Table~\ref{tab:penalty} we fitted $D$ and $S$ separately at twice their respective thresholds. Their median RMSEs were $6.2\times10^{-8}$ and $2.2\times10^{-8}$ and neither produced any fit below $-10^{-10}$. Among the 800 endpoints, 42 returned BFGS success, 731 reported precision loss and 27 reached the iteration limit. All passed both endpoint checks. Recomputing both centered losses in extended precision and adding the squared penalty changed the objective by at most $4.0\times10^{-14}$. Low residual errors in this experiment concern reconstruction of a known target. The calculation does not use noisy copies or select a common penalty for new targets.

\section{Shared Predictors on Blurred Accelerometer Signals}\label{app:shared}

\paragraph{Task.}
Can a network learn a known inverse and then lose accuracy while its training objective continues to fall?
We used one 24-bin UCI HAR window for each of six activities per participant, selected and binned as in Appendix~\ref{app:field}.
The official training split supplied 126 windows from 21 people, the test split 54 from nine others.
For a standardized target $x$ the model saw only $u=\zsc(Bx)$, where $B$ convolves with $(a,1-2a,a)$ and repeats the endpoints. The blur is synthetic. For all $a$ used here, $B$ preserves constants and is strictly diagonally dominant. Thus $\zsc(B^{-1}u)=x$. We used the same test participants across studies, without using their errors to fit models, tune parameters or select checkpoints.

\paragraph{Models and losses.}
A single set of weights predicted $\zsc(u+f(u))$ across all training windows. The dense network had one hidden tanh layer with bias and a linear readout without bias. The convolutional control used 24 tanh channels on seven-bin neighborhoods with replicated boundaries, followed by a shared linear combination at each bin. Both models used independent centered Gaussian weights of variance reciprocal to fan-in and biases of standard deviation $0.1$. We rescaled the readout once to give the initial unstandardized residual a training RMS of $0.005$. This quantity differs from initial reconstruction error, which includes the blur.
We trained all parameters in binary64. We paired initial weights and, for Adam, shuffled batches across losses. We used $D$, $S$, matched log $D$ and MSE. The gradient used the mean over windows divided by 24, including both moving self arguments. For sign checks we used the mean loss per window before division.

\paragraph{Optimization and event definition.}
Full-batch L-BFGS-B used no bounds, memory 15, at most 40 line-search steps, tolerances $10^{-14}$ for function reduction and $10^{-10}$ for the projected gradient, and at most 400 accepted steps. Adam used batches of 21, learning rate $0.001$, moments $0.9,0.999$, denominator offset $10^{-8}$ and no weight decay. We recorded the initial state, every accepted step or every fourth epoch, and the endpoint.
Let $r_0,r_*,r_T$ be initial, lowest recorded and final training RMSE pooled over windows and time, and $J$ the mean loss. We counted a strict departure when
\[
 r_*\leq0.01,\quad r_*<0.9r_0,\quad r_T\geq0.02,\quad r_T-r_*\geq0.01,\quad J_0\geq0,\quad J_T<-10^{-8}.
\]
The first two conditions define a near fit. Nonnegative objectives cannot meet the last condition, so we compare their reconstruction errors directly. All results use the recorded endpoint regardless of solver status.

\subsection{Initial fits and repetition with new starts}
With $a=0.08$ and a width-192 MLP, the first three starts (seeds 677141--677143) all met the event for each of $D$ and $S$ under L-BFGS-B at $\gamma=2$. Median test RMSE at the step of lowest training RMSE and at the endpoint went from $0.0163$ to $0.1161$ for $D$ and from $0.0158$ to $0.2345$ for $S$. At $\gamma=8$ both losses ended negative but neither had a strict departure across the three starts. The CNN had none at either temperature. Under Adam at $\gamma=2$ the MLP had $0/3$ departures for $D$ and $3/3$ for $S$ at 400 epochs. Extending those same runs to 1,600 epochs gave $2/3$ and $3/3$, respectively. For the three Adam pilot runs with $D$, median test RMSE rose from $0.01383$ at 400 epochs to $0.04645$ at 1,600 epochs. The CNN again had none. The architecture comparison changes both capacity and receptive field.

\begin{table}[H]
\centering
\caption{In the HAR setting of Figure~\ref{fig:shared}, $S$ showed strict departures under both solvers, while $D$ did so only under L-BFGS-B. Errors are medians over three fresh starts (width 192, 21 training participants, $a=0.08$, $\gamma=2$). For $D$ and $S$ under L-BFGS-B, the median of the training minima equals the minimum of the median curve. Test DTW is $\sqrt{\overline{C}/24}$ for mean optimal squared path cost $\overline{C}$.}\label{tab:shared-fit}
\begin{tabular}{llrrrrr}
\toprule
Solver & Loss & Train minimum & Train end & Test end & Test DTW & Departures \\
\midrule
L-BFGS-B & $D$ & .00716 & .10629 & .12065 & .11798 & 3/3 \\
 & $S$ & .00884 & .21245 & .23128 & .22021 & 3/3 \\
 & Matched log $D$ & .00201 & .00201 & .01815 & .01815 & 0/3 \\
 & MSE & .000015 & .000015 & .01823 & .01823 & 0/3 \\
\midrule
Adam & $D$ & .00629 & .00674 & .01400 & .01400 & 0/3 \\
 & $S$ & .00829 & .11505 & .12094 & .11828 & 3/3 \\
 & Matched log $D$ & .00410 & .00796 & .01527 & .01527 & 0/3 \\
 & MSE & .00343 & .00747 & .01554 & .01554 & 0/3 \\
\bottomrule
\end{tabular}
\end{table}

\subsection{Can the local test predict the first width with departures?}
We fixed $a=0.08$, $\gamma=2$, three new seeds (771401--771403) and widths $23,32,48,64,96,128,192$. We took nested groups of 7, 14 and 21 people in a deterministic hash order, with 42, 84 and 126 windows respectively. Adam ran for 400 epochs, giving 800, 1,600 or 2,400 updates. These groups differ in composition and in Adam update count. The full-cohort, widest setting in Figure~\ref{fig:shared} repeats the initial architecture and temperature. Its selection was informed by the first fits. All 126 L-BFGS-B fits of $D$ or $S$ in this grid reached the iteration limit.

\paragraph{Constructed fits.}
Before optimization, we constructed one numerical interpolation point per width, group and seed. With at least as many units as windows, the initial hidden activation matrix had full row rank. Its pseudoinverse gave a readout mapping the activations to $X-U$, where rows of $X,U$ are the targets and inputs. At smaller widths we used a linear approximation. If $Q$ is an orthonormal basis of the zero-mean time plane, set the first 23 hidden columns to $bQ$ with zero biases and their readout to $Q^\top(B^{-1}-I)/b$, where $b=10^{-9}$. Set other readout rows to zero. The raw prediction tends to $UB^{-1}$ as $b\to0$. This construction uses large readout weights and is exact only in the limit. Maximum observed absolute discrepancy after standardization was below $7.7\times10^{-14}$.

We restricted the two output Hessians to the resolved Jacobian range at these constructed fits. In the narrow construction the raw sample columns are spanned numerically by $U$, a constant and the remaining hidden activations, with arbitrary centered output coefficients. We checked the activation and derivative columns against this span, using a relative rank cutoff of $10^{-9}$. We included the derivative of standardization and tested for a shared direction with both summed quadratic forms below $-10^{-6}$ per unit stacked raw norm. The test used the minimum eigenvalues of convex combinations and explicit directions, with a $10^{-9}$ guard. For detected directions we checked signs on the actual network at both signs of a step of raw RMS $10^{-4}$. We used none of these constructed weights or directions to initialize training.

\begin{table}[H]
\centering
\caption{Of 252 runs, 177 ended with negative loss but only 29 met the strict departure criterion. Curvature forecasts yielded 43 false positives and nine true positives across 84 conditions. Each loss and solver has 63 runs (first four counts) and 21 combinations of width and cohort size (last four). We take separate majorities over three seeds for forecasts and departures.}\label{tab:shared-counts}
\begin{tabular}{llrrrrrrrr}
\toprule
Solver & Loss & Near fit & $J_T<-10^{-8}$ & Both & Departure & TP & FP & FN & TN \\
\midrule
L-BFGS-B & $D$ & 24 & 46 & 9 & 9 & 3 & 10 & 0 & 8 \\
 & $S$ & 15 & 56 & 8 & 7 & 2 & 11 & 0 & 8 \\
Adam & $D$ & 35 & 23 & 5 & 1 & 0 & 13 & 0 & 8 \\
 & $S$ & 18 & 52 & 12 & 12 & 4 & 9 & 0 & 8 \\
\midrule
Total & & 92 & 177 & 34 & 29 & 9 & 43 & 0 & 32 \\
\bottomrule
\end{tabular}
\end{table}

\paragraph{Forecast errors.}
The 39 positive forecasts among 63 constructed fits applied to both losses and optimizers. The first predicted widths were 32, 64 and 96 in increasing order of group size. Only Adam with $S$ and 21 participants reproduced the predicted first width. Of 84 majority comparisons, 43 disagreed, all false positives. The grid ended without expansion under the one-third disagreement rule. Across individual runs there were also two false negatives. Of the 129 individual false positives, 109 finished negative without reaching a near fit. Seven participants gave 81 negative endpoints in 84 runs and zero near fits. Both separately trained losses departed from the same initialization in $6/63$ L-BFGS-B pairs and $0/63$ Adam pairs. The six pairs all used width 192 with 14 or 21 participants. The 252 control runs are excluded from Table~\ref{tab:shared-counts}. A common direction at one constructed solution need not occur along the learned trajectory. A single loss can also depart without a direction shared by both.

\subsection{Checkpoint selection on separate training trajectories}\label{app:checkpoints}
We split the 21 development participants into three fixed folds of seven, training on 14 and validating on seven. We used the same nine test participants as above. The design crossed folds, seeds 61041--61043, $a\in\{0.04,0.15\}$, the width-192 MLP and the CNN, and eight objectives. These were $D,S$ at $\gamma\in\{1,2,8\}$, matched log $D$ at $\gamma=2$, and MSE. We trained 288 models with Adam for 400 epochs. We replayed each rule on the same recorded checkpoints, fixing the selection before evaluating the test predictions.

The two sign rules stop at the first checkpoint where either one training window or the entire training mean falls below $-10^{-8}$. We used epoch 400 when no alarm occurred. Validation stopping restores the best validation RMSE seen when ten consecutive checks (40 epochs) fail to improve it, or at the horizon. We count paired differences within $10^{-10}$ as ties.

\begin{table}[H]
\centering
\caption{Stopping at the first negative mean loss lowered test RMSE relative to epoch 400 in all 86 MLP runs with an alarm. Validation stopping gave lower test RMSE than the alarm rule in 83 of 108 runs overall. Each row covers 54 fits. The last three counts compare the alarm rule with validation, using epoch 400 if no alarm occurred.}\label{tab:shared-stop}
\begin{tabular}{lrrrrrr}
\toprule
& & & \multicolumn{3}{c}{Median test RMSE} & \\
\cmidrule(lr){4-6}
Loss & Mean alarms & Departures & Epoch 400 & Mean alarm & Validation & Lower / tied / higher \\
\midrule
$D$ & 32/54 & 1/54 & .05032 & .03985 & .03174 & 16 / 0 / 38 \\
$S$ & 54/54 & 21/54 & .17850 & .04683 & .03106 & 4 / 5 / 45 \\
\bottomrule
\end{tabular}
\end{table}

The mean alarm triggered in 86 of 108 MLP runs with $D$ or $S$. It followed the training RMSE minimum in 84 runs and coincided with it in two. All 86 had lower test RMSE and test DTW error at the alarm than at epoch 400. Across all 108 runs, validation stopping gave lower test RMSE in 83 and the mean alarm rule in 20, with five ties (Table~\ref{tab:shared-stop}).

The first individual negative preceded the minimum training RMSE in 94 of 108 MLP runs. Under $S$, stopping at that individual alarm beat stopping at the mean alarm in all 27 weak-blur comparisons and lost all 27 strong-blur comparisons.

Selecting the lowest training RMSE up to the mean alarm or horizon recovered the full-trajectory training minimum in all 108 cases. In a post hoc check we exchanged those budgets across the eight other runs with the same loss, blur and temperature. Even these reassigned budgets recovered the training minimum in $417/432$ comparisons for $D$ and $395/432$ for $S$. Thus the timing result alone gives limited evidence for a special role of the sign. CNN training produced no mean alarms or strict departures in 108 fits with $D$ or $S$. The 72 control runs produced no individual or mean alarms. Sign and departure are dependent by definition. The counts reuse participants, checkpoints and paired starts and do not estimate a population rate.

\subsection{A shared seven-tap filter at identity}\label{app:filter}
The filter control uses the same 126 training windows and 54 test windows, with no input blur. Let $A_x$ contain seven shifted copies of $x$ with replicated boundaries. Predict $\zsc(x+A_xw)$ using the same seven coefficients for all windows. At $w=0$ every prediction is exact. The mean training objective is $D/24$ averaged over windows. For each temperature we selected the lowest objective among the identity and two bounded L-BFGS-B fits, preferring identity on a tie. The starts were $0.04$ times independent standard Gaussians (PCG64 seeds 71931 and 71932), the bounds were $[-0.5,0.5]$ and the budget was 80 iterations with function and gradient tolerances $10^{-14}$ and $10^{-9}$.

At $\gamma=0.25$ the second fit was selected. At $\gamma=2,8$ the identity was selected. Across all three temperatures the largest median test RMSE was $9.42\times10^{-10}$. To evaluate the effect of sharing for each loss $L=D,S$, we computed the parameter Hessian at the identity. Stationarity gives $\sum_i J_i^\top H_{L,i}J_i/(126\cdot24)$, where $J_i$ is the output Jacobian. The central tap changes only scale. After removing it, the smallest eigenvalues at the three temperatures were $0.688,0.389,0.129$ for $D$ and $0.739,0.596,0.266$ for $S$. At $\gamma=8$, 19 individual sharp-loss filter Hessians had a negative direction even though the average was positive definite on the remaining six taps.

\section{Directional Tests and Sensitivity to the Detection Threshold}\label{app:map-comparison}
\subsection{Comparing two tests on the same signals}\label{app:grid}
On a separate grid of ten lengths and ten temperatures, we compared the full test of Proposition~\ref{prop:test} with testing only the two extreme eigenvectors of $H_D$ at margin $10^{-6}$. The full test retained every detection, leaving the ramp count at 29/100 and increasing the counts from 94/800 to 116/800 for Gaussian noise and from 214/800 to 239/800 for Gaussian walks. All 1,700 cases were resolved, including a detection on one of eight Gaussian targets at $n=10$, $\gamma=4$.

\subsection{Sensitivity of the four-family panel}\label{app:panel-sensitivity}
Figure~\ref{fig:map} uses a separate design with four signal families, 32 parent records per family, four lengths and eight temperatures. Tables~\ref{tab:threshold} and~\ref{tab:efftemp} summarize its 4,096 decisions.

\begin{table}[H]
\centering
\caption{Raising the curvature margin $\tau$ from $10^{-6}$ to $10^{-3}$ retained \DetectHigh{} of \DetectTotal{} detections in Figure~\ref{fig:map}. Each family has 1,024 cases (32 records, four lengths, eight temperatures). Bounds straddling $\tau$ left \UnresolvedMid{} cases unresolved at $10^{-4}$ and \UnresolvedHigh{} at $10^{-3}$. Depth summarizes detections at $10^{-6}$ by median, 10th percentile and median relative to $\max(\|H_D\|_2,\|H_S\|_2)$, all in units of $10^{-3}$.}\label{tab:threshold}
\normalsize
\begin{tabular}{@{}lrrrrrr@{}}\toprule
& \multicolumn{3}{c}{Detections at $\tau$} & \multicolumn{3}{c}{Depth ($\times10^{-3}$)}\\
\cmidrule(lr){2-4}\cmidrule(l){5-7}
Family & $10^{-6}$ & $10^{-4}$ & $10^{-3}$ & Median & 10\% & Rel.\\\midrule
\ThresholdRows
\bottomrule\end{tabular}
\end{table}

\begin{table}[H]
\centering
\caption{Above an effective temperature of $10^{2.5}$, we detected shared saddles in 98 of 103 walks and 31 of 309 smooth curves. Entries give detections/cases at $\tau=10^{-6}$ by $\gamma/\overline{\Delta^2}$, where $\overline{\Delta^2}$ is the mean squared increment after standardization.}\label{tab:efftemp}
\small
\begin{tabular}{@{}lrrrr@{}}\toprule
$\gamma/\overline{\Delta^2}$ & iid & Walk & Smooth & UCR\\\midrule
\EffTempRows
\bottomrule\end{tabular}
\end{table}

For $\gamma/\overline{\Delta^2}>10^{2.5}$, the bounds indicate a shallow saddle in \SmoothHotShallow{} of \SmoothHotUndetected{} undetected smooth cases and rule one out in \SmoothHotNone{}. The rest are unresolved at zero threshold.

\paragraph{Sampling for Figure~\ref{fig:map}.}
We fixed the eight temperatures and four lengths before the new counts were examined. Each Gaussian family used 32 independent parent records. Every shorter target is a prefix of its own record. For the smooth family, six independent Gaussian coefficients define a fixed sum of sine and cosine pairs at frequencies 1, 2 and 3 cycles per record, with coefficient scales $1/k^2$. Each curve was sampled on $j/n$, $0\le j<n$. From GunPoint, ECGFiveDays, Coffee and Trace in the \href{https://www.cs.ucr.edu/~eamonn/time_series_data_2018/}{UCR Archive}, we took eight eligible training rows per collection, in a prespecified hash order, without labels. Each native series was averaged into $n$ equal time bins. The temperature grid was fixed across collections, independent of classification accuracy. At $n=128,\gamma=64$ the collection counts were $1,8,8,8$ in the order just given. The four-collection mean is descriptive.

For each curvature sign, a unit tangent gives an upper bound on the minimax value in Proposition~\ref{prop:test}, and a convex combination of Hessians gives a lower bound. We used a numerical guard $10^{-10}\max(1,\|H_D\|_2,\|H_S\|_2)$ and kept unresolved bounds separate. None of the 4,096 repeated target--length--temperature comparisons was unresolved at the primary threshold. A threshold of $10^{-6}\max(\|H_D\|_2,\|H_S\|_2)$ changed 38 decisions, all in smooth or UCR records. A separate implementation of complex-step differentiation checked 57 conditions. The largest absolute discrepancy among tested Hessian components was below $9.62\times10^{-14}$. All 29 whole-matrix checks agreed on the decision. The frequency panel uses double precision.

\paragraph{Depth, thresholds and effective temperature.}
Tables~\ref{tab:threshold} and~\ref{tab:efftemp} reuse the stored bounds of the 4,096 decisions without new Hessians. Depth is minus the upper bound for the shared descent value $\min_{\|v\|=1}\max\{v^\top H_Dv,v^\top H_Sv\}$, attained by an explicit tested direction. Decisions at $10^{-4}$ and $10^{-3}$ apply the primary rule, with the same guard, to the same lower and upper bounds. Recomputing the primary and relative decisions in this way reproduced all 4,096 stored labels. For the effective temperature we regenerated every target with the locked panel code. All 512 targets matched their stored SHA-256 fingerprints. An undetected cell still shows a numerical shared saddle when both tested upper bounds lie below minus the guard, and the numerical bounds exclude a shared saddle when the lower bound for the shared descent value is at least the guard. The counts above separate these outcomes for smooth targets.

\clearpage
\section{Why a Fixed Smooth Cost Cannot Work at Every Temperature}\label{app:fixed-impossible}
\begin{proof}[Proof of Proposition~\ref{prop:fixed-impossible}]
Fix $n\ge10$. Let $U\subset\RR^p$ be open and connected and let $c:U\times U\to[0,\infty)$ be finite, symmetric, zero on the diagonal, $C^2$ near it and independent of temperature. Assume $c\not\equiv0$. The two cases below use different temperature limits. In each case both scores are negative on the \emph{same} pair at the \emph{same} temperature.

\paragraph{A positive quadratic term somewhere.}
At $(z,z)$ both first derivatives vanish by nonnegativity. For any unit vector $e$ consider $C(s,t)=c(z+se,z+te)$. Symmetry and $C(t,t)=0$ give $C_{11}=C_{22}=-C_{12}$ at $(0,0)$. Write $A=C_{22}(0,0)/2\ge0$. If $A>0$ for some $z,e$, then for fixed real $a,b$,
\[
 \frac{c(z+\epsilon a e,z+\epsilon b e)}{A\epsilon^2}\longrightarrow (a-b)^2 .
\]
Take the strictly increasing pair in Theorem~\ref{thm:saddle} at one of its temperatures $g>0$ for this $n$. Embed each entry $a$ by $a\mapsto z+\epsilon a e$, which lies in $U$ for small $\epsilon$. At $\gamma=A\epsilon^2g$ the three grids use the rescaled costs above at temperature $g$. By finiteness of the grids and positivity of their partitions, both centered scores divided by $A\epsilon^2$ converge to their strictly negative squared-cost values. This gives a pair for every sufficiently small $\gamma$, with $e=1$ on a scalar interval.

\paragraph{All diagonal quadratic terms vanish.}
Choose $z_0,z_M$ with $c(z_0,z_M)>0$. Join these fixed endpoints by a Lipschitz polygonal path in $U$, and take its values $z_i$ at times $i/M$, $0\le i\le M$. On a scalar interval take the increasing segment, interchanging the endpoints if necessary. Write $C_{ij}=c(z_i,z_j)$. Taylor expansion in the second argument gives
\[
 \delta_M=\max_{|i-j|\le2} C_{ij}=o(M^{-2}).
\]
Indeed the first and second derivatives in that argument vanish at each diagonal point. The Taylor remainder is uniform by continuity on a compact neighborhood of the diagonal over the path, and the displacements are $O(1/M)$.

Let $W_{kl}$ denote the probability of visiting cell $(k,l)$ under a uniform path on the $n\times n$ grid. For any fixed pair $x,y$, both losses converge as $\gamma\to\infty$ to
\[
 B(x,y)=\sum_{k,l} W_{kl}
 \left[c(x_k,y_l)-\tfrac12 c(x_k,x_l)-\tfrac12 c(y_k,y_l)\right].
\]
For $S$ this follows by uniform limiting weights. For $D$ expand the log partition to first order in $1/\gamma$. The three path counts agree, so their log terms cancel. We have $W=W^\top$, $W_{11}=W_{nn}=1$ and $w=W_{1n}>0$.

For $0\le i\le M-3$ and $i+2\le j\le M-1$ take $x=(z_i,T,z_{j+1})$ and $y=(z_{i+1},T,z_j)$ with the same $n-2$ interior entries $T$ in each word. In the scalar case choose them strictly increasing between $z_{i+1}$ and $z_j$. Since $W$ and $c$ are symmetric, the terms involving $T$ cancel in pairs. We write $B_{ij}=B(x,y)$ and obtain from the four corners
\[
 B_{ij}=C_{i,i+1}+C_{j,j+1}+w\Delta_{ij},\qquad
 \Delta_{ij}=C_{ij}+C_{i+1,j+1}-C_{i,j+1}-C_{i+1,j}.
\]
Summing first over $j$ and then over $i$ yields
\[
 \sum_{i+2\le j}\Delta_{ij}=-C_{0M}+\sum_{i=0}^{M-2}C_{i,i+2}-\sum_{i=1}^{M-2}C_{i,i+1}
 =-C_{0M}+o(1).
\]
The two nonnegative corner terms together sum to at most $M^2\delta_M=o(1)$. Hence $\sum B_{ij}\to-w c(z_0,z_M)<0$, with $n$ fixed. Choose a finite mesh and a pair with $B_{ij}<0$. Holding this pair fixed makes both losses negative at every sufficiently high temperature.
\end{proof}

The signals in this proposition need not have unit variance. No regularity away from the diagonal is used. For $c\equiv0$ both centered scores vanish at equal lengths, so excluding that cost is necessary.

\section{Why Two Symbols Suffice at Any Fixed Temperature}\label{app:sharp-proof}

We prove Theorem~\ref{thm:sharp-impossible}. Label the symbols $0,1$ and fix $q=\exp(-d/\gamma)\in(0,1)$. If $h(P)$ counts the unequal cells visited by $P$, including either endpoint when unequal, then $H_P=d\,h(P)$. In $\mathcal Q=q\,\partial_q$ only the formal weight varies. We hold the words, cost and block ratios fixed. For strings $U,V$ we have
\[
 Z_{UV}(q)=\sum_P q^{h(P)},\qquad
 \frac{S^c_\gamma(X,Y)}{d}
 =\mathcal Q\log Z_{XY}-\tfrac12\mathcal Q\log Z_{XX}-\tfrac12\mathcal Q\log Z_{YY}.
\]
Each $\mathcal Q\log Z$ equals $\sum_P h(P)q^{h(P)}/Z$. The goal is to reduce the mean mismatch count in the cross alignment relative to the self alignments.

\paragraph{Construction.}
Choose $0<\varepsilon\le\min\{1/256,(1-q)^3/4\}$ and set $r=1-\varepsilon$. For each sufficiently large $n$ let
\[
 k=\left\lfloor\frac{n}{8-4\varepsilon}\right\rfloor,\qquad
 m=\lfloor n/2\rfloor-2k,\qquad L=n-m-2k-1,\qquad N=2k+1.
\]
Use exponents for repetition and bars for block boundaries. Take
\[
 X=0^m\mid 1^L\mid 0^k 1 0^k,\qquad
 Y=0^k 1 0^k\mid 1^L\mid 0^m .
\]
These reversals each have $\lfloor n/2\rfloor$ zeros and $\lceil n/2\rceil$ ones. We have $m=rN+O(1)$ and $L=m+2k+O(1)$. In each alignment grid, pair the first blocks, the middle blocks and the last blocks to form three rectangles. With $X$ indexing rows and $Y$ indexing columns, their limiting ratios of rows to columns are $r,1,1/r$. Both self grids have three square rectangles.

In the cross grid the isolated $1$ marks a column in the first rectangle and a row in the last. Shortening the opposite block reduces the expected visit count on each slice to first order in $\varepsilon$. Boundary effects enter only at second order. The bound $1/256$ controls paths far from the diagonal, and $(1-q)^3/4$ controls the transitions.

\paragraph{Step 1. Rectangle counts and trimming.}
Let $\Delta(a,b)$ count paths from $(0,0)$ to $(a,b)$ with the three allowed steps. For aspect ratio $\lambda>0$ put
\[
 p=p(\lambda)=\frac{\lambda}{1+\sqrt{1+\lambda^2}},\qquad
 \tau=\tau(\lambda)=\frac{1-p}{1+p}=p(1/\lambda),\qquad u=p(1)=\sqrt{2}-1 .
\]
Then $p+\tau+p\tau=1$. As $b\to\infty$ with $a=\lambda b+O(1)$, \citet[Example~3.2]{pemantle2002} obtain
\begin{equation}\label{eq:sharp-count}
 \Delta(a,b)=(C_\lambda+o(1))\,b^{-1/2}p^{-a}\tau^{-b},\qquad C_\lambda>0 .
\end{equation}
For all $a,b\ge0$ an upper bound is $C'_\lambda(b+1)^{-1/2}p^{-a}\tau^{-b}$.

Indeed, in each of the $b+1$ columns independently take $j$ vertical steps with probability $(1-p)p^j$, $j\ge0$. Between columns independently take a diagonal step with probability $p/(1+p)$ and a horizontal step otherwise. Each path to $(a,b)$ has probability $(1-p)p^a\tau^b$. In each of the first $b$ columns the row increment is the sum of a geometric count and a Bernoulli indicator, with mean $2p/(1-p^2)=\lambda$ and variance $\sigma^2>0$. The last column adds one geometric count.

Let $\phi,\psi$ be the characteristic functions of one such sum and the extra geometric variable, respectively. Fourier inversion gives the probability of displacement $a$ as the integral of $\psi(\omega)\phi(\omega)^b e^{-ia\omega}/(2\pi)$ over $[-\pi,\pi]$. Since the sum has positive mass at both $0$ and $1$, $|\phi(\omega)|<1$ for $0<|\omega|\le\pi$. Near zero, $e^{-i\lambda \omega}\phi(\omega)=1-\sigma^2 \omega^2/2+O(|\omega|^3)$. Hence $|\phi(\omega)|\le e^{-c \omega^2}$ throughout for some $c>0$, giving the upper bound. When $a=\lambda b+O(1)$, substituting $\omega=v/\sqrt b$ and using Gaussian domination gives probability asymptotic to $(2\pi b\sigma^2)^{-1/2}$, proving~\eqref{eq:sharp-count}.

Consequently, shortening the two displacements by fixed nonnegative integers $h_1,h_2$ gives
\begin{equation}\label{eq:sharp-trim}
 \frac{\Delta(a-h_1,b-h_2)}{\Delta(a,b)}\longrightarrow p^{h_1} \tau^{h_2} .
\end{equation}
The ratio is bounded by a constant times $p^{h_1}\tau^{h_2}$ even for varying trims if $b-h_2$ remains at least a fixed positive fraction of $b$. Trims at opposite ends add.

\paragraph{Step 2. An isolated column or row.}
Choose a path uniformly in a rectangle of zeros except for a column $C$ of ones. If $V_C$ counts vertical steps in that column, the mismatch count is $1+V_C$. Removing the first $j$ such steps from a path with $V_C\ge j$ gives a bijection onto all paths to $(a-j,b)$. By~\eqref{eq:sharp-trim}, $\Pr(V_C\ge j)\to p^j$. Thus the partition divided by the path count tends to
\[
 \Phi(p)=\sum_{j\ge0}(1-p)p^j q^{1+j}=\frac{q(1-p)}{1-qp},
 \qquad \mathcal Q\log\Phi(p)=\frac{1}{1-qp}.
\]
An exceptional row gives $\Phi(\tau)$ by transposition. Fixed trims leave these limits unchanged because the limiting aspect ratio is preserved and the exceptional slice remains inside.

\paragraph{Step 3. An exceptional row and column in a self alignment.}
Here $a,b=2k+O(1)$ and the exceptional row and column have indices $R,C=k+O(1)$, including after fixed trims. For any $(i,j)$ within fixed distance of $(R,C)$, the probability of a visit is
\[
 \frac{\Delta(i,j)\Delta(a-i,b-j)}{\Delta(a,b)}=O(k^{-1/2})
\]
by~\eqref{eq:sharp-count}. Away from the intersection the mismatch count is $2+V_C+H_R$, where $H_R$ counts horizontal steps in row $R$. We show that the two step counts converge jointly to independent geometric variables.

Fix $j,\ell\ge0$. Consider paths avoiding $(R,C)$ with $V_C\ge j$ and $H_R\ge\ell$. If the path finishes column $C$ above row $R$, delete the first $j$ vertical steps there. Row $R$ shifts to $R-j$, where we delete the first $\ell$ horizontal steps, all strictly to the right of $C$. The image consists of exactly the paths to $(a-j,b-\ell)$ finishing column $C$ above row $R-j$. Inserting the steps in reverse order recovers the original path uniquely. In the other case the path finishes row $R$ to the left of $C$. The transposed operation gives exactly the smaller paths finishing row $R$ to the left of $C-\ell$.

The images are disjoint. A smaller path missing $[R-j,R]\times[C-\ell,C]$ must pass to its right above it or below it to its left, so it belongs to one of the images. The fraction meeting this bounded rectangle tends to zero by the same visit estimate. Applying~\eqref{eq:sharp-trim} to the smaller grid and restoring the negligible intersection event gives $\Pr(V_C\ge j,H_R\ge\ell)\to u^{j+\ell}$. The self rectangle therefore contributes $\Phi(u)^2$. All the rectangle limits hold also after applying $\mathcal Q$ to the normalized partitions, since $q^h$ and $h q^h$ are bounded and tend to zero as $h\to\infty$.

\paragraph{Step 4. Transitions between rectangles.}
For each grid divide $Z$ by the product $M_0$ of the three full counts $\Delta(a,b)$, using displacements equal to the block sizes minus one. First sum over paths visiting the rectangles in order and trimming at most $k/4$ rows or columns at each end of each rectangle. Between two consecutive rectangles such a path either takes the direct diagonal step or crosses one of the two adjacent regions of mismatches. The isolated symbols lie too far inside their blocks to affect a crossing.

Write $(p_1,\tau_1),(p_2,\tau_2)$ for the parameters of the consecutive rectangles. In the upper right region the path leaves the last column of the first rectangle $h_1$ rows above its bottom and enters the next rectangle on its top row, $h_2$ columns from the left edge. By~\eqref{eq:sharp-trim} these trims give a limiting factor $p_1^{h_1} \tau_2^{h_2}$. The exit step is $(x,1)$ and the entrance step is $(1,y)$ with $x,y\in\{0,1\}$. The steps between them contribute their row and column displacements to $h_1,h_2$ in addition to $x,y$, respectively. A sequence of $j$ intervening steps visits $j+1$ mismatched cells. Summing over both endpoint choices and all intervening steps gives
\[
 W(v,w)=q(1+v)(1+w)\sum_{j\ge0}\big[q(v+w+vw)\big]^j
       =\frac{q(1+v)(1+w)}{1-q(v+w+vw)}
\]
at $(v,w)=(p_1,\tau_2)$. The lower left crossing exchanges axes. Including the direct diagonal gives the transition factor
\[
 B((p_1,\tau_1),(p_2,\tau_2))=1+W(p_1,\tau_2)+W(\tau_1,p_2).
\]
The largest geometric ratio is $\rho=q[1+\sqrt2(\tau(r)-u)]$. Since $0<p'(\lambda)\le1/2$, we have $|\tau'(\lambda)|=2p'(\lambda)/(1+p(\lambda))^2\le1$. Hence $\tau(r)-u\le\varepsilon\le(1-q)^3/4$, so $\rho<1$.

For fixed transitions the three trimmed path sums multiply, with the middle rectangle trimmed at both ends. The bound after~\eqref{eq:sharp-trim} is uniform under the cutoff. The within-rectangle averages of $q^h$ and $h q^h$ are bounded. For $i,j$ intervening steps at the two boundaries, summing over step choices thus bounds the contribution and its $\mathcal Q$ derivative by $C(1+i+j)\rho^{i+j}$. Each fixed pair eventually meets the cutoff. Dominated convergence gives the product of the limiting factors, with convergence also after applying $\mathcal Q$.

\paragraph{Step 5. Paths outside the cutoff.}
For large $k$, the boundary offset is at most $|N-m|=2\varepsilon k+O(1)<k/32$. Any path staying within $|i-j|<k/16$ visits all three rectangles in order since the two boundaries are separated by $L$ cells. At a crossing, each trim is at most the distance from the diagonal plus the boundary offset and one step, hence less than $k/4$. Every omitted path therefore reaches $|i-j|\ge k/16$.

Put $T=n-1$. In an unrestricted walk assign probabilities $u,u,u^2$ to the two axial steps and the diagonal step. Each path to $(T,T)$ occurs as an initial segment with probability $u^{2T}$. These events are disjoint since a walk cannot revisit $(T,T)$. The moment generating function of the increment in $i-j$ satisfies $2u\cosh\theta+u^2\le e^{\theta^2/2}$. At any step up to $2T$, taking $\theta=(k/16)/(2T)$ bounds either tail at $k/16$ by $\exp(-(k/16)^2/(4T))$. A union bound gives at most $4T e^{-c_0 k}u^{-2T}$ omitted paths with $c_0=1/10240$, since $T\le10k$ for large $k$.

By~\eqref{eq:sharp-count},
\[
 \log(M_0 u^{2T})=2T\log u-\sum_{\rm rectangles}(a\log p+b\log\tau)+O_\varepsilon(\log k)
 =k f(\varepsilon)+O_\varepsilon(\log k).
\]
On self grids $f=0$. On the cross grid $f=4[(1+r)\log u-r\log p(r)-\log\tau(r)]$. Using $2p(r)/(1-p(r)^2)=r$ gives $f'(\varepsilon)=4\log(p(r)/u)$. Since $f(0)=f'(0)=0$ and $|f''|=4/(r\sqrt{1+r^2})<3$ for $\varepsilon\le1/256$, we get $f\ge-3\varepsilon^2/2>-c_0/2$. Thus the omitted count divided by $M_0$ decays exponentially, controlling both the partition and its derivative since $q^h,hq^h$ are bounded.

\paragraph{Step 6. The sign after centering.}
Let $B_\lambda=B((p(\lambda),\tau(\lambda)),(u,u))$. Exchanging axes or rectangles preserves $B$, and $\tau(1/r)=p(r)$. Thus $Z/M_0$ tends to $\Phi(p(r))^2B_r^2$ on the cross grid and $\Phi(u)^2B_1^2$ on each self grid. Write $z=u-p(r)$, $b_1=(1+u)(1+p(r))$ and $b_2=(1+u)(1+\tau(r))$. Using $b_1 b_2=4$ in $B_r=1+\sum_{i=1}^2 qb_i/(1+q-qb_i)$ gives
\[
 J=b_1+b_2-4=\frac{z^2}{1-z/\sqrt2},\qquad
 \frac{B_r}{B_1}=\frac{1}{1-KJ},\qquad K=\frac{q(1+q)}{(1-q)^2}.
\]
The isolated symbols contribute at first order in $z$ and transitions at second order. Taking logarithmic derivatives at fixed $r$ with $K'(q)=(1+3q)/(1-q)^3$ and $\alpha=1-qu$ gives
\[
 \lim_{n\to\infty}\frac{S^c_\gamma(X,Y)}{2qd}
 =-\frac{z}{\alpha(\alpha+qz)}+\frac{(1+3q)z^2}{(1-q)^3(1-z/\sqrt2-Kz^2)}.
\]
Here $0<z\le\varepsilon/2\le(1-q)^3/8$, so $Kz^2\le1/32$ and $1-z/\sqrt2-Kz^2>1/2$. The second term is below $8z^2/(1-q)^3\le z$, and the first is below $-z$ since $\alpha+qz<1$. Thus $S^c_\gamma<0$ for every sufficiently large $n$.

\paragraph{Why the length depends on the weight.}
At $q=1$ paths are uniform. Binary mismatch on $0,1$ equals squared difference, so the centered mean mismatch count is $(X-Y)^\top\Pi(X-Y)>0$ for distinct equal-length words (Proposition~\ref{prop:limits}). Below any length bound only finitely many pairs occur, so all retain positive scores for $q$ sufficiently close to one. On $\pm1$ the even-length examples are standardized.

\paragraph{A separate 128-point example.}
We selected $X=1^{30}\,0^{22}\,1^3\,0^{21}\,1\,0^{21}\,1^{30}$ by search and took $Y=\operatorname{rev} X$. Map $0,1$ to $-1,+1$ respectively. Each occurs 64 times. Write $Z_\times=Z_{XY}$ and $Z_\circ=Z_{XX}=Z_{YY}$ by reversal. For $q\in[0.042,0.137]$, both $Z_\times-Z_\circ$ and $q(Z_\times'Z_\circ-Z_\times Z_\circ')$ are negative, giving $D>0>S$. For either polynomial $P$, exact expansion gives strictly negative coefficients for $(1+t)^{\deg P}P((0.042+0.137t)/(1+t))$, including both endpoints. The interval includes $q=e^{-4/\gamma}$ for $\gamma\in[1.5,2]$ and $q=e^{-2}/(2-e^{-2})$ for the matched log cost with $\delta=r^2$ at $\gamma=2$ (equivalently, $\delta=r^2/2$ at $\gamma=1$). In the latter case $S/G(X,X)\simeq-3.25\%$.

\subsection{Seven points with the matched log cost}\label{app:matched-example}
For $R=(0,300,0,0,1,0,0)$ selected by search, take $x=\zsc(R)$, $y=\operatorname{rev} x$ and $\gamma=s=1/5$. With $\delta=r^2/2$ this gives
\[
 1.1542820113 < D^{c_\gamma}_\gamma(x,y) < 1.1542820114,\qquad
 -6.197809\cdot10^{-6}< S^{c_\gamma}_\gamma(x,y)<-6.197808\cdot10^{-6}.
\]
For raw difference $b$, $\delta=(7b)^2/(2V)$ with $V=7\sum_i R_i^2-(\sum_i R_i)^2$. On each grid we group all $8{,}989$ paths, endpoints included, by multiset of nonzero differences and sum weights and weighted costs with multiplicities. We use 80-digit outward rounding, widening correctly rounded logarithms and exponentials by one representable step on each side. These comparisons do not determine curvature at agreement.

\clearpage
\section{Standalone Python Verification of the Ten-Point Example}\label{app:standalone}
Run the code with Python 3 and the standard library. The first row gives the two losses at the endpoints $(x,y)$ of Theorem~\ref{thm:saddle}. The next two rows give the directional curvatures at their standardized midpoint $m$ along $v$ and $w$. We use full squared costs, 50-digit decimal arithmetic and centered differences with $h=10^{-7}$. The loss at agreement vanishes, and each perturbed score recomputes both self terms. Table~\ref{tab:ten} in Appendix~\ref{app:ten} gives rigorous bounds.
\begingroup
\footnotesize
\begin{verbatim}
from decimal import Decimal as R, getcontext
getcontext().prec = 50

def unit(x):
    norm = sum(R(a)**2 for a in x).sqrt()
    return [R(a)/norm for a in x]

def z(x):
    mu = sum(x, R(0))/len(x)
    return [u*R(len(x)).sqrt() for u in unit([a-mu for a in x])]

def move(x, v, t):
    return z([a+t*b for a,b in zip(x,v)])

def raw(x, y, g):
    Z, M = {(0,0): R(1)}, {}
    for i,a in enumerate(x,1):
        for j,b in enumerate(y,1):
            prev = [(i-1,j), (i,j-1), (i-1,j-1)]
            c = (a-b)**2
            w = (-c/g).exp()
            Z[i,j] = w*sum(Z.get(k,0) for k in prev)
            M[i,j] = w*sum(M.get(k,0) for k in prev) + c*Z[i,j]
    return -g*Z[i,j].ln(), M[i,j]/Z[i,j]

def loss(x, y, g):
    triples = zip(raw(x,y,g), raw(x,x,g), raw(y,y,g))
    return [a-(b+c)/2 for a,b,c in triples]

def check(x, y, m, v, w, g, h=R("1e-7")):
    def show(pair):
        print(*(format(a,".12f") for a in pair))
    show(loss(x,y,g))
    for u in (v,w):
        p,q = [loss(m,move(m,u,t),g) for t in (h,-h)]
        show((a+b)/h**2 for a,b in zip(p,q))

x = z([-24,-23,-18,-17,-4,4,17,18,23,24])
y = z([-24,-22,-21,-13,-8,8,13,21,22,24])
m = z([a+b for a,b in zip(x,y)])
v = unit([b-a for a,b in zip(x,y)])
w = unit([1,-1,0,0,0,0,0,0,-1,1])
check(x,y,m,v,w,5/(1734*(R(811)/810).ln()))
\end{verbatim}
\endgroup
\noindent\textbf{Expected output.} The columns give the ordinary and sharp values, respectively.
\par\smallskip
{\centering\small
\begin{tabular}{@{}lrr@{}}
\toprule
Quantity & Ordinary $D$ & Sharp $S$\\
\midrule
Loss at $(x,y)$ & $-0.000352584955$ & $-0.001262950541$\\
Curvature at $m$ along $v$ & $-0.003478536001$ & $-0.011841701119$\\
Curvature at $m$ along $w$ & $0.792103938014$ & $0.823415559243$\\
\bottomrule
\end{tabular}
\par}


\begin{thebibliography}{23}
\providecommand{\natexlab}[1]{#1}
\providecommand{\url}[1]{\texttt{#1}}
\expandafter\ifx\csname urlstyle\endcsname\relax
  \providecommand{\doi}[1]{doi: #1}\else
  \providecommand{\doi}{doi: \begingroup \urlstyle{rm}\Url}\fi

\bibitem[{Allen Institute MindScope Program}(2019)]{allen2019}
{Allen Institute MindScope Program}.
\newblock {Allen Brain Observatory} -- {Neuropixels Visual Coding}.
\newblock Dataset, Allen Institute for Brain Science, 2019.
\newblock URL \url{https://registry.opendata.aws/allen-brain-observatory/}.
\newblock Accessed December 10, 2026.

\bibitem[Anguita et~al.(2013)Anguita, Ghio, Oneto, Parra, and
  Reyes-Ortiz]{anguita2013}
Anguita, D., Ghio, A., Oneto, L., Parra, X., and Reyes-Ortiz, J.~L.
\newblock A public domain dataset for human activity recognition using
  smartphones.
\newblock In \emph{Proceedings of ESANN}, pp.\  437--442, 2013.
\newblock URL
  \url{https://www.esann.org/sites/default/files/proceedings/legacy/es2013-84.pdf}.

\bibitem[Blondel et~al.(2021)Blondel, Mensch, and Vert]{blondel2021}
Blondel, M., Mensch, A., and Vert, J.-P.
\newblock Differentiable divergences between time series.
\newblock In \emph{Proceedings of AISTATS}, volume 130 of \emph{PMLR}, pp.\
  3853--3861, 2021.
\newblock URL \url{https://proceedings.mlr.press/v130/blondel21a.html}.

\bibitem[Chen \& Yuan(1999)Chen and Yuan]{chen1999}
Chen, X. and Yuan, Y.-x.
\newblock A note on quadratic forms.
\newblock \emph{Mathematical Programming}, 86:\penalty0 187--197, 1999.
\newblock URL
  \url{https://publish.illinois.edu/xinchen/files/2012/12/qf_mp.pdf}.

\bibitem[Cuturi(2011)]{cuturi2011}
Cuturi, M.
\newblock Fast global alignment kernels.
\newblock In \emph{Proceedings of ICML}, pp.\  929--936, 2011.
\newblock URL \url{https://icml.cc/2011/papers/489_icmlpaper.pdf}.

\bibitem[Cuturi \& Blondel(2017)Cuturi and Blondel]{cuturi2017}
Cuturi, M. and Blondel, M.
\newblock Soft-{DTW}: a differentiable loss function for time-series.
\newblock In \emph{Proceedings of ICML}, volume~70 of \emph{PMLR}, pp.\
  894--903, 2017.
\newblock URL \url{https://proceedings.mlr.press/v70/cuturi17a.html}.

\bibitem[Cuturi et~al.(2007)Cuturi, Vert, Birkenes, and Matsui]{cuturi2007}
Cuturi, M., Vert, J.-P., Birkenes, {\O}., and Matsui, T.
\newblock A kernel for time series based on global alignments.
\newblock In \emph{IEEE International Conference on Acoustics, Speech and
  Signal Processing}, pp.\  II--413--II--416, 2007.
\newblock \doi{10.1109/ICASSP.2007.366260}.
\newblock URL \url{https://arxiv.org/abs/cs/0610033}.

\bibitem[Dau et~al.(2019)Dau, Bagnall, Kamgar, Yeh, Zhu, Gharghabi,
  Ratanamahatana, and Keogh]{dau2019}
Dau, H.~A., Bagnall, A., Kamgar, K., Yeh, C.-C.~M., Zhu, Y., Gharghabi, S.,
  Ratanamahatana, C.~A., and Keogh, E.
\newblock The {UCR} time series archive.
\newblock \emph{IEEE/CAA Journal of Automatica Sinica}, 6\penalty0
  (6):\penalty0 1293--1305, 2019.
\newblock \doi{10.1109/JAS.2019.1911747}.

\bibitem[Feydy et~al.(2019)Feydy, S\'ejourn\'e, Vialard, Amari, Trouv\'e, and
  Peyr\'e]{feydy2019}
Feydy, J., S\'ejourn\'e, T., Vialard, F.-X., Amari, S.-i., Trouv\'e, A., and
  Peyr\'e, G.
\newblock Interpolating between optimal transport and {MMD} using {Sinkhorn}
  divergences.
\newblock In \emph{Proceedings of AISTATS}, volume~89 of \emph{PMLR}, pp.\
  2681--2690, 2019.
\newblock URL \url{https://proceedings.mlr.press/v89/feydy19a.html}.

\bibitem[Helwig et~al.(2015{\natexlab{a}})Helwig, Pignanelli, and
  Sch{\"u}tze]{helwig2015}
Helwig, N., Pignanelli, E., and Sch{\"u}tze, A.
\newblock Condition monitoring of hydraulic systems.
\newblock UCI Machine Learning Repository, 2015{\natexlab{a}}.
\newblock URL \url{https://doi.org/10.24432/C5CW21}.

\bibitem[Helwig et~al.(2015{\natexlab{b}})Helwig, Pignanelli, and
  Sch{\"u}tze]{helwig2015system}
Helwig, N., Pignanelli, E., and Sch{\"u}tze, A.
\newblock Condition monitoring of a complex hydraulic system using multivariate
  statistics.
\newblock In \emph{IEEE International Instrumentation and Measurement
  Technology Conference}, pp.\  210--215, 2015{\natexlab{b}}.
\newblock \doi{10.1109/I2MTC.2015.7151267}.

\bibitem[Holder \& Bagnall(2026)Holder and Bagnall]{holder2026}
Holder, C. and Bagnall, A.
\newblock {Soft-MSM}: Differentiable context-aware elastic alignment for time
  series.
\newblock arXiv:2605.00069v1, 2026.
\newblock URL \url{https://arxiv.org/abs/2605.00069v1}.

\bibitem[Le~Guen \& Thome(2019)Le~Guen and Thome]{leguen2019}
Le~Guen, V. and Thome, N.
\newblock
  {\href{https://proceedings.neurips.cc/paper/2019/hash/466accbac9a66b805ba50e42ad715740-Abstract.html}{Shape
  and time distortion loss for training deep time series forecasting models}}.
\newblock In \emph{Advances in Neural Information Processing Systems},
  volume~32, 2019.

\bibitem[Marteau \& Gibet(2015)Marteau and Gibet]{marteau2015}
Marteau, P.-F. and Gibet, S.
\newblock On recursive edit distance kernels with application to time series
  classification.
\newblock \emph{IEEE Transactions on Neural Networks and Learning Systems},
  26\penalty0 (6):\penalty0 1121--1133, 2015.
\newblock \doi{10.1109/TNNLS.2014.2333876}.

\bibitem[Pemantle \& Wilson(2002)Pemantle and Wilson]{pemantle2002}
Pemantle, R. and Wilson, M.~C.
\newblock Asymptotics of multivariate sequences: {I}. {Smooth} points of the
  singular variety.
\newblock \emph{Journal of Combinatorial Theory, Series A}, 97\penalty0
  (1):\penalty0 129--161, 2002.
\newblock \doi{10.1006/jcta.2001.3201}.

\bibitem[Pollard et~al.(2026)Pollard, Moody, Lehman, Gow, Fernandes, Xie,
  Johnson, Mark, and Heldt]{physionet}
Pollard, T., Moody, B.~E., Lehman, L.-w.~H., Gow, B.~J., Fernandes, C., Xie,
  C., Johnson, A., Mark, R.~G., and Heldt, T.
\newblock {PhysioNet} as a global platform for biomedical research.
\newblock \emph{Nature Health}, 1:\penalty0 792--795, 2026.
\newblock \doi{10.1038/s44360-026-00096-z}.

\bibitem[Reyes-Ortiz et~al.(2013)Reyes-Ortiz, Anguita, Ghio, Oneto, and
  Parra]{uci}
Reyes-Ortiz, J., Anguita, D., Ghio, A., Oneto, L., and Parra, X.
\newblock Human activity recognition using smartphones.
\newblock UCI Machine Learning Repository, 2013.
\newblock URL \url{https://doi.org/10.24432/C54S4K}.

\bibitem[Siegle et~al.(2021)Siegle, Jia, Durand, Gale, Bennett,
  et~al.]{siegle2021}
Siegle, J.~H., Jia, X., Durand, S., Gale, S., Bennett, C., et~al.
\newblock Survey of spiking in the mouse visual system reveals functional
  hierarchy.
\newblock \emph{Nature}, 592:\penalty0 86--92, 2021.
\newblock \doi{10.1038/s41586-020-03171-x}.

\bibitem[Tanaka(2026)]{truthmines}
Tanaka, T.
\newblock When the global alignment kernel is positive semidefinite.
\newblock {Truth Mines}, GitHub commit eea14e8, 2026.
\newblock See the
  \href{https://github.com/tomato414941/truth-mines/blob/eea14e83f812e57ae727a74d6f9ad50e0f3ac9bb/experiments/global-alignment-kernel/README.md}{original
  proof and verification scripts} and the
  \href{https://github.com/truth-mines/global-alignment-kernel-psd/tree/1fb0d5ee37d0400730dde7b982599abd57fc1157}{standalone
  Lean 4 formalization}.

\bibitem[Wagner et~al.(2020)Wagner, Strodthoff, Bousseljot, Kreiseler, Lunze,
  Samek, and Schaeffter]{ptbxl}
Wagner, P., Strodthoff, N., Bousseljot, R.-D., Kreiseler, D., Lunze, F.~I.,
  Samek, W., and Schaeffter, T.
\newblock {PTB-XL}, a large publicly available electrocardiography dataset.
\newblock \emph{Scientific Data}, 7:\penalty0 154, 2020.
\newblock \doi{10.1038/s41597-020-0495-6}.

\bibitem[Wagner et~al.(2022)Wagner, Strodthoff, Bousseljot, Samek, and
  Schaeffter]{ptbxlrelease}
Wagner, P., Strodthoff, N., Bousseljot, R.-D., Samek, W., and Schaeffter, T.
\newblock {PTB-XL}, a large publicly available electrocardiography dataset
  (version 1.0.3).
\newblock PhysioNet, 2022.
\newblock URL \url{https://doi.org/10.13026/kfzx-aw45}.

\bibitem[Xu et~al.(2026)Xu, Wang, Yu, and Ma]{xu2026}
Xu, Y.-J., Wang, W.-C., Yu, S.-W., and Ma, J.-W.
\newblock Unsupervised anti-aliasing interpolation of regularly sampled seismic
  data via soft dynamic time warping divergence distance.
\newblock \emph{Petroleum Science}, 2026.
\newblock \doi{10.1016/j.petsci.2026.06.031}.

\bibitem[Yuan(1990)]{yuan1990}
Yuan, Y.
\newblock On a subproblem of trust region algorithms for constrained
  optimization.
\newblock \emph{Mathematical Programming}, 47:\penalty0 53--63, 1990.
\newblock \doi{10.1007/BF01580852}.

\end{thebibliography}
\end{document}